# Tail-aware canopy height mapping reveals slope-dependent underestimation of National Forest Inventory tree heights in broadleaf forests

Tackang Yang[1,2], Youngryel Ryu[1,2,3,4*], Philippe Ciais[5], Changhyun Choi[4], Ibrahim Fayad[5], Yang Su[5,6], Yunsoo Nam[2,3], Hee Han[4,7], Joong-Hoon Shin[7], Sungchan Jeong[8,9], Jooseo Lee[3], Gahyeon Lim[10], Youngkeun Song[1,2,11], Han-Soo Kim[12]

1 Interdisciplinary Program in Landscape Architecture, Seoul National University, Seoul, Republic of Korea

2 Integrated Major in Smart City Global Convergence, Seoul National University, Seoul, Republic of Korea

3 Department of Landscape Architecture and Rural Systems Engineering, Seoul National University, Seoul, Republic of Korea

4 Research Institute of Agriculture and Life Sciences, Seoul National University, Seoul, Republic of Korea

5 Laboratoire des Sciences du Climat et de l’Environnement, CEA CNRS UVSQ Orme des Merisiers, 91190 Gif-sur-Yvette, France

6 CNRS & Département d'Informatique, École Normale Supérieure – PSL, 45 Rue d'Ulm, 75005 Paris, France

7 Department of Agriculture, Forestry and Bioresources, Seoul National University, Seoul, Republic of Korea

8 NASA Postdoctoral Program Fellow, NASA Ames Research Center, Moffett Field, CA, USA

9 Earth Science Division, NASA Ames Research Center, Moffett Field, CA, USA

10 Interdisciplinary Program in Agricultural and Forest Meteorology, Seoul National University, Seoul, Republic of Korea

11 Department of Environmental Design, Graduate School of Environmental Studies, Seoul National University, Seoul, Republic of Korea

12 Climate, Environment and Energy Research Division, Gyeonggi Research Institute, Suwon, Republic of Korea

* Corresponding author:

Youngryel Ryu

Department of Landscape Architecture and Rural Systems Engineering, Seoul National

University, Seoul 08826, Republic of Korea

Email: yryu@snu.ac.kr

# Abstract

National-scale evaluation of the accuracy of field-measured National Forest Inventory (NFI) tree heights remains limited. Deep learning-based canopy height mapping can serve as an independent reference for evaluating NFI accuracy, but it carries its own limitation: predictions become unreliable in the tails of the height distribution, where training samples are sparse. To address this limitation, we developed a new modeling framework, the Residual-corrected Adaptive Regression Ensemble (RARE), and applied it to a U-Net model for canopy height mapping over the Republic of Korea, using Google Satellite Embedding as input and Global Ecosystem Dynamics Investigation (GEDI) data as the target. RARE uses inter-model disagreement among ensemble members as a proxy for data sparsity to adaptively reweight their contributions and apply residual correction in sparsely sampled regions, reducing the imbalance in prediction accuracy across the height distribution while allowing a small trade-off in overall accuracy. In GEDI-based evaluation, predictions from the U-Net model without RARE began to saturate above 30 m. RARE reduced this saturation and decreased the balanced mean absolute error (bMAE) from 5.46 to 5.22 m, while MAE slightly increased from 3.43 to 3.49 m and $R^2$ decreased from 0.72 to 0.70. When evaluated against independent airborne laser scanning (ALS) data, our GEDI-based canopy height map (CHM) with RARE achieved a bMAE of 8.84 m, MAE of 3.34 m and $R^2$ of 0.37, substantially outperforming existing global CHMs (bMAE of 11.77-16.46 m) and our GEDI-based CHM without RARE (bMAE of 10.68 m). Finally, in the comparison to NFI, we found a nationwide pattern in which CHM values exceeded NFI height measurements by an increasing margin on sloped terrain. Using independent ALS data as an anchor to attribute the CHM and NFI difference, we found that NFI heights are underestimated in broadleaf forests on terrain steeper than 15°, with the underestimation intensifying as slope increases. Given that broadleaf forests on terrain steeper than 15° account for 39.9% of the forest area in the Republic of Korea, NFI bias is likely to have non-negligible consequences for downstream applications relying on NFI data, such as the National Greenhouse Gas Inventory.

# 1. Introduction

The reliability of National Greenhouse Gas Inventories (NGHGI) for forests depends on the reliability of the National Forest Inventories (NFI) from which forest carbon stocks are derived. Under the Paris Agreement, countries agreed to set Nationally Determined Contributions (NDCs), pledging the reduction of carbon emissions to mitigate climate change. Conserving and enhancing forest carbon sinks, as well as reducing deforestation, are key components of these pledges, together accounting for about 25% of the emission reductions under the full implementation of NDCs (Grassi et al., 2017). Forest carbon sinks are often quantified as the year-to-year change in forest carbon stocks, and NFI-derived carbon stocks serve as the primary basis for this accounting in NGHGIs (IPCC, 2006). These carbon stocks are estimated from several NFI variables, including diameter at breast height (DBH), tree height, and species. Building confidence in each of these variables is a stepping stone toward more reliable NGHGIs, and this work takes that step for tree height, evaluating whether NFI tree heights are reliable enough to support national-scale carbon accounting.

National-scale evaluations of NFI tree-height measurements remain limited. Although uncertainty in field-measured tree height has been widely reported, findings differ on whether this uncertainty mainly reflects random measurement error or systematic bias (Andersen et al., 2006; De Petris et al., 2022; Jurjević et al., 2020; Larjavaara & Muller-Landau, 2013; Stereńczak et al., 2019; Wang et al., 2019). When systematic bias has been reported, its direction has varied across studies, including method-dependent bias between tangent and sine measurements in tropical forests, underestimation in some deciduous stands, overestimation of tall trees in boreal forests, and species-specific patterns such as oak overestimation (Jurjević et al., 2020; Larjavaara & Muller-Landau, 2013; Stereńczak et al., 2019; Wang et al., 2019). Therefore, the reliability of NFI tree heights cannot be assumed a priori and should be evaluated empirically for each operational inventory system. In one of the few national-scale evaluations of NFI measurement uncertainty, Yanai et al. (2023), comparing field-crew and quality-assurance-crew measurements in the U.S. Forest Inventory and Analysis (FIA) program, reported tree height as a variable with relatively poor agreement between the two crews. However, this approach requires independent quality-assurance remeasurements within a highly standardized inventory protocol, which are not available in many NFI systems.

Wall-to-wall canopy height mapping offers an opportunity to evaluate NFI tree heights at the national scale. Airborne laser scanning (ALS) provides a powerful reference for assessing canopy height, but few countries have nationwide ALS coverage. With the launch of the Global Ecosystem Dynamics Investigation (GEDI) mission (Dubayah et al., 2020), canopy height measurements have become sufficiently scalable for nation-scale applications, although the footprints are spatially sparse, separated by approximately 60 m along-track and 600 m across-track, and affected by geolocation errors (Schleich et al., 2023; Tang et al., 2023). To address these limitations, researchers have applied deep learning approaches that integrate dense satellite imagery (e.g., Sentinel-1/-2 and Landsat) with sparse GEDI observations to generate wall-to-wall canopy height maps (CHMs) (Fayad et al., 2024; Lang et al., 2023; Pauls et al., 2024; Potapov et al., 2021; Schwartz et al., 2023; Su et al., 2025). Since then, continued efforts have focused on improving the accuracy of these CHMs.

Deep learning-based CHMs provide spatially continuous coverage, but their accuracy is not uniform across the range of canopy heights. In previous studies, the resulting CHMs often show a blind spot over certain canopy height ranges (Liu et al., 2023; Pauls et al., 2024), which correspond to the ranges where relatively few samples are available for model training. Such degradation in deep learning model performance on underrepresented samples is a widely reported phenomenon known as deep imbalanced regression (Lim et al., 2025; Yang et al., 2021), where predictions are biased toward the densely sampled major distribution. Solutions to deep imbalanced regression have been proposed, yet they often improve performance on rare extremes at the cost of reduced accuracy for the major distribution (Lim et al., 2025; Ren et al., 2022; Yang et al., 2021). Beyond the imbalanced distribution of training samples, model performance is also shaped by the information available in the model inputs as well as model architecture and optimization. Global CHMs based on different satellite inputs and modeling approaches can produce different estimates of canopy height even when trained against common GEDI observations (Lang et al., 2023; Pauls et al., 2024; Potapov et al., 2021). Thus, uneven accuracy across canopy heights cannot be attributed solely to the imbalance in the target distribution, motivating consideration of both imbalanced regression and the input representation available to the model.

In this work, we ask whether NFI height measurements are accurate enough in the Republic of Korea, using wall-to-wall CHM as an independent reference. This evaluation is only as reliable as the CHM itself. To this end, we develop the Residual-corrected Adaptive Regression Ensemble (RARE), which aims to improve accuracy on the sparsely sampled height ranges while mitigating the performance loss on the major distribution inherent in existing imbalanced-regression techniques. RARE achieves this by using the disagreement among an ensemble of models as a proxy for data sparsity, increasing the contribution of tail-emphasizing models and applying a residual correction only where this disagreement is high. To complement RARE with a richer input representation, we use Google Satellite Embedding (GSE), a foundation model-based representation for Earth observation that integrates information from multiple Earth observation data sources (Brown et al., 2025). Building on this CHM, we compare canopy heights against NFI measurements across the Republic of Korea, and we use independent ALS as an anchor to attribute the resulting discrepancies to the NFI and CHM sides separately. This study thus offers both a methodological contribution to canopy height mapping under imbalanced data and a nationwide assessment of the reliability of NFI heights.

# 2. Methods

## *2.1. Study area and NFI data*

The study area is the inland of the Republic of Korea, where mountainous terrain dominates the landscape and approximately 70% of the land is covered by temperate forest (36.9% of conifer, 31.8% of broadleaf, and 26.5% of mixed forests in 2020). We analyzed inland provinces including Busan, Daegu, Daejeon, Gangwondo, Gwangju, Gyeonggido, Gyeongsangbukdo, Gyeongsangnamdo, Incheon, Jeollabukdo, Jeollanamdo, Sejong, Seoul, Ulsan, Chungcheongbukdo, and Chungcheongnamdo (Figure A. 1).

The NFI of the Republic of Korea operates on a very dense network of permanent plots that have been measured every five years since 2006. Prior inventories did not use this permanent-plot system, so the permanent-plot records begin in 2006. The NFI adopts a grid-based sampling design in which sampling points are first distributed across the entire national territory at regular intervals of approximately 2-4 km, and plots are established only in forested regions. Under this design, the current NFI comprises approximately 4,000 permanent forest plots. Each permanent plot contains four circular subplots, each with an area of 0.04 ha.

In each subplot, all trees were measured for DBH, whereas height was measured for a subsample of at least ten trees. The height sample was distributed across DBH classes and prioritized normally growing dominant and co-dominant trees. Height was measured with a hypsometer, a handheld instrument that determines tree height trigonometrically from a measured distance and the angles to the apex and base of the stem. For trees without measured height, height was predicted from DBH using height-DBH allometric equations (Section 4.2). In this study, we used only measured heights to avoid the uncertainty associated with height–DBH allometric equations.

## *2.2. GEDI data*

For the target data of our canopy height mapping model, we used GEDI L2A products provided by the Land Processes Distributed Active Archive Center (LP DAAC). We used the relative height (RH) 95 metric derived from the four power beams acquired during nighttime observations, which previous studies have shown to match well with the $95^{th}$ percentile of canopy height derived from ALS within GEDI footprints (Potapov et al., 2021; Zhu et al., 2022). We verified this choice by comparing GEDI RH95, RH98, and RH100 with definition-matched ALS canopy heights within the 25 m GEDI footprints (Table A. 1). We further restricted the dataset to GEDI acquisitions from April to October to represent leaf-on canopy conditions across the study area. GEDI observations were retained if they met the following filtering criteria:

- Beam sensitivity of at least 95%
- Valid detected modes
- Quality flag equal to one
- Degrade flag equal to zero
- Energy total of at least 5,000
- RH95 ≤ 50 m

The 50 m threshold was chosen to allow a margin above the tallest trees expected in the study area: none of the 165,261 tree heights measured in the 8th NFI (2021-2025) exceeded 40 m (maximum 38.9 m), and only 22 exceeded 35 m. We rasterized the filtered GEDI RH95 metrics to a 10 m spatial resolution using the footprint center coordinates (Schwartz et al., 2023). The resulting dataset contained approximately 3.43 million observations and produced four annual GEDI RH95 target maps in the Republic of Korea from 2019 to 2022.

## *2.3. RARE framework*

To improve accuracy on sparsely sampled height ranges while mitigating performance degradation on densely sampled height ranges, we developed RARE (Figure 1A). RARE is a residual-corrected adaptive regression ensemble framework composed of models trained with different degrees of loss reweighting toward sparsely sampled height ranges. The key premise of RARE is that these constituent models tend to produce similar predictions where training samples are abundant, but their predictions increasingly diverge where training samples are sparse for tails of the distribution of height. At inference, however, the true height of a pixel is unknown, and so is the sampling density of the corresponding height range in the training data. RARE therefore uses the standard deviation across constituent model predictions ($\sigma$) (Equation (1)), which can be computed during inference, as a proxy for training data sparsity in the height distribution. A small $\sigma$ indicates strong agreement among the constituent models, whereas a large $\sigma$ indicates greater disagreement associated with sparsely sampled height ranges. Because this signal identifies where the constituent models are more likely to be affected by sparse training data, it can be used not only to adjust their relative contributions but also to guide an additional correction of systematic residual errors. Accordingly, Equation (2) defines the RARE prediction as the result of two sequential steps: RARE first adaptively weights the constituent models at each pixel (Equation (4)) and then applies residual correction where model disagreement is high (Equation (5)). For pixel $i$, we define the model disagreement as

$$\sigma_i = \text{standard deviation}\left(\hat{y}_{i,1}, \cdots, \hat{y}_{i,M}\right) \tag{1}$$

where $\hat{y}_{i,m}$ is the prediction of constituent model $m$ for pixel $i$, and $M$ is the number of constituent models. The final RARE prediction is

$$\hat{y}_{RARE,i} = \hat{y}_{adapt,i} + C(\sigma_i) \tag{2}$$

where $\hat{y}_{adapt,i}$ is the adaptive regression ensemble prediction and $C(\sigma_i)$ is the residual correction for pixel $i$.

To implement the adaptive regression ensemble and residual correction in Equation (2), we used a gating function, $\phi(\cdot)$, to control when and to what extent the $\sigma_i$ signal is propagated to both components (Equation (3)). Specifically, the gating function incorporates a Rectified Linear Unit (ReLU) operation to suppress the $\sigma_i$ signal when model disagreement is below a threshold:

$$\phi(\sigma_i; \theta, \tau) = tanh\left(\frac{max(0, \sigma_i - \theta)}{\tau}\right) \tag{3}$$

where $\theta$ determines the threshold for activating the $\sigma_i$ signal and $\tau$ controls the scaling of the gating function above the threshold (Figure A. 2). Both $\theta$ and $\tau$ are global parameters shared across pixels, whereas $\phi(\sigma_i; \theta, \tau)$ varies among pixels according to $\sigma_i$. The threshold $\theta$, which determines the activation of the gating function, was defined as the onset of the upper tail in the distribution of $\sigma_i$. Specifically, $\theta$ was identified as the knee point of the log density of $\sigma_i$ using the Kneedle algorithm. We set $\tau$ to the $99^{th}$ percentile of $\sigma_i$ to ensure that the gating function operates within the linear regime of the hyperbolic tangent function.

To propagate the gated $\sigma_i$ signal to the adaptive regression ensemble, we defined the ensemble prediction for pixel $i$ and its constituent model weights as

$$\hat{y}_{adapt,i} = \frac{\sum_{m=1}^{M} (w_m(\sigma_i) \cdot \hat{y}_{i,m})}{\sum_{m=1}^{M} w_m(\sigma_i)}; \;\; w_m(\sigma_i) = \alpha_m + \beta_m \cdot \phi(\sigma_i; \theta, \tau) \tag{4}$$

where $w_m(\sigma_i)$ is the adaptive weight assigned to constituent model $m$ at pixel $i$. The parameter $\alpha_m$ represents the baseline contribution of constituent model $m$, whereas $\beta_m$ controls the additional contribution of that model as the model disagreement increases.

To propagate the gated $\sigma_i$ signal to the residual correction, we defined

$$C(\sigma_i) = \lambda \cdot \phi(\sigma_i; \theta, \tau) \tag{5}$$

where $\lambda$ controls the magnitude of the residual correction. The residual correction is not proportional to the constituent model weights; rather, the adaptive weights and residual correction are separately parameterized but driven by the same gated model disagreement. This residual correction was introduced because the adaptive regression ensemble alone may not fully eliminate systematic residual errors in sparsely sampled height ranges. When $\sigma_i \leq \theta$, the ReLU operation sets the gating value to zero. Consequently, the adaptive regression ensemble in Equation (4) uses only the baseline weights $\alpha_m$, and the residual correction in Equation (5) becomes zero. When $\sigma_i > \theta$, the gating value progressively increases with model disagreement, allowing the $\sigma_i$ signal to modify the constituent model weights and activate residual correction.

To train constituent models for RARE, we trained five models with different magnitudes of Label Distribution Smoothing (LDS) (Yang et al., 2021). LDS is a technique that reweights the loss according to the effective label distribution to improve model performance in regions where target data are scarce. The effective label distribution is a kernel-smoothed version of the original label distribution (i.e., the distribution of GEDI), which accounts for the statistical dependence among samples with similar label values (Parzen, 1962). This smoothing step is necessary because using the original label distribution for reweighting does not capture dependence among adjacent labels and can result in inaccurate reweighting (Yang et al., 2021). To construct the effective label distribution, we applied a Gaussian kernel with a size of five and a standard deviation of two, which produced the best performance in the original study (Yang et al., 2021). For the five models, we used four different reweighting exponents (−1/4, −1/2, −3/4, and −1) together with a baseline model trained without LDS reweighting (Figure 1A).

To determine the parameters required to operate RARE, we optimized 11 parameters, comprising five baseline weights ($\alpha_m$), five adaptive weighting parameters ($\beta_m$), which serve as the intercept and slope, respectively, of each constituent model weight in Equation (4), and one residual correction parameter independent of model m ($\lambda$) in Equation (5). We sequentially optimized $\alpha_m$, $\beta_m$, and $\lambda$ on the validation set (Section 2.4) using the limited-memory Broyden–Fletcher-Goldfarb-Shanno algorithm with bound constraints (L-BFGS-B). Sequential fitting was used so that each component was estimated conditional on the preceding component, preserving the intended hierarchy of RARE: the baseline ensemble was established first, the disagreement-dependent adjustment was added second, and residual correction was estimated last from the errors remaining after the adaptive regression ensemble. First, we optimized $\alpha_m$ to determine the baseline contribution of each constituent model. Second, we optimized $\beta_m$ while fixing $\alpha_m$, allowing the constituent model contributions to vary according to the gated $\sigma_i$ signal. Finally, we optimized $\lambda$ while fixing both $\alpha_m$ and $\beta_m$, so that the residual correction was estimated after the adaptive regression ensemble had been established. In the second and third steps, we applied LDS with a reweighting exponent of −1/2 to the loss function to place greater emphasis on errors in sparsely sampled height ranges. We used an exponent of −1/2 because it showed favorable performance compared to other reweighting exponents in Yang et al. (2021).

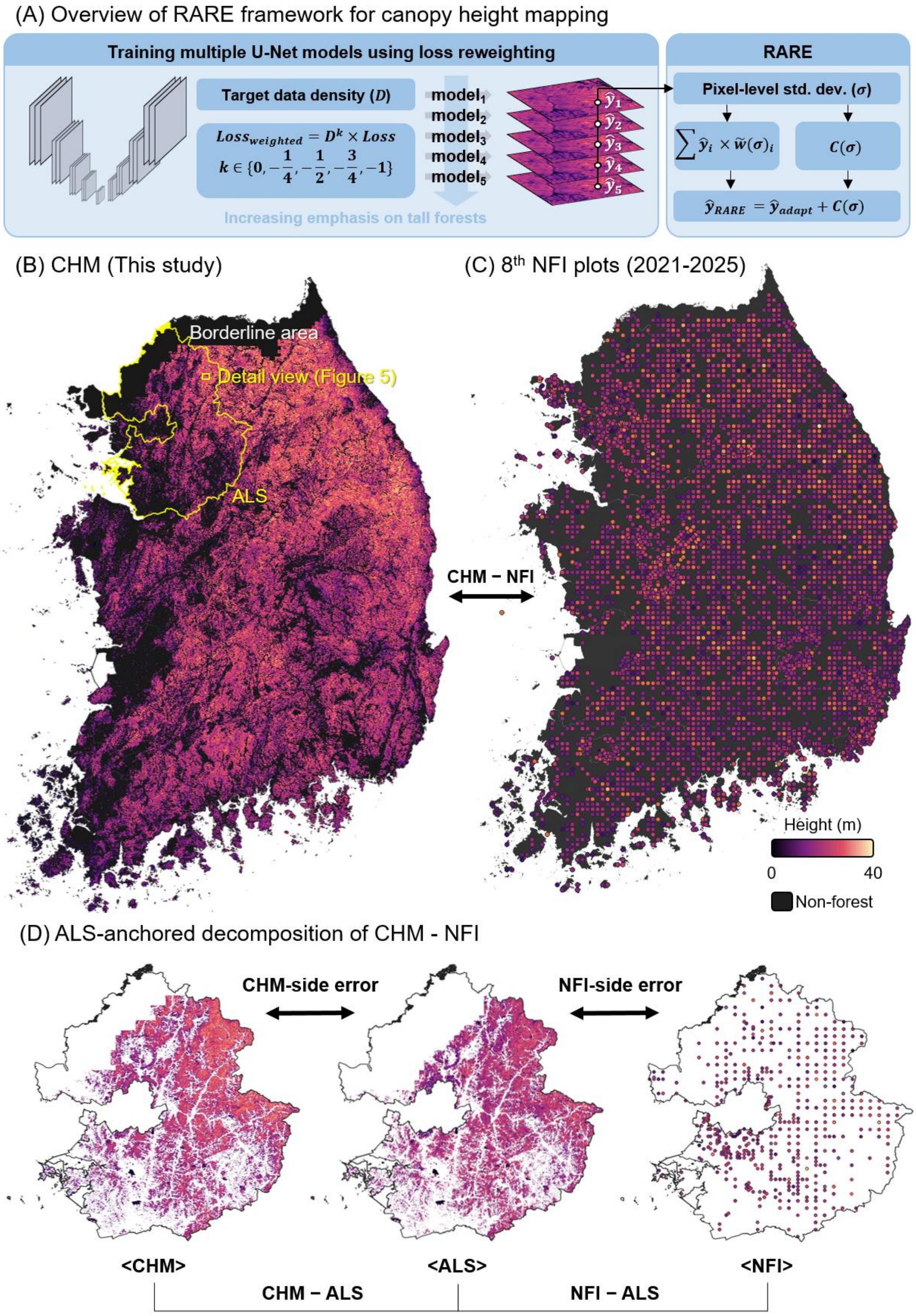

**Figure 1** (A) Overview of the proposed canopy height mapping framework. (B) Canopy height map (CHM) of this study and (C) $8^{th}$ National Forest Inventory (NFI) plots used for the nationwide evaluation of NFI height measurements. For (C), each point represents one permanent NFI plot comprising four subplots. Individual subplots are not distinguishable at the map scale. (D) Overview of the airborne laser scanning (ALS)-anchored decomposition that separates the CHM − NFI into a CHM-side error (CHM − ALS) and an NFI-side error (NFI − ALS), where ALS serves as the height reference (anchor).

### *2.4. Canopy height mapping*

To generate wall-to-wall CHMs, we adapted the U-Net architecture proposed by Ronneberger et al. (2015), a convolutional neural network (CNN) (Figure 1A). For the input, we used Google Satellite Embedding (GSE) (Brown et al., 2025). GSE is an annual analysis-ready product at 10 m resolution designed for Earth observation tasks, providing a 64-channel embedding that integrates information from multiple data sources, including optical, thermal, SAR, elevation, LiDAR, climate, gravity fields, land cover, and text-based information. Our dataset consisted of 17,859 samples of 256 × 256 input–target image pairs, split into training (80%), validation (10%), and test (10%) sets. Data splitting was performed at the tile level, such that each 256 × 256 tile was assigned entirely to either the training, validation, or test set, with no tile shared across subsets. We applied data augmentation techniques including rotations (90°, 180°, and 270°), horizontal flips, and vertical flips, each with a probability of 50%. For the loss function, we used Huber loss (Huber, 1964) with a transition parameter of three to make the model more robust to outliers (Fayad et al., 2024). Training was performed with a batch size of 64 using the Adam optimizer, and models were trained for up to 500 epochs with early stopping based on the mean absolute error (MAE) on the validation set. Using this training configuration, we trained five constituent models (GSE Baseline, GSE + LDS-1/4, GSE + LDS-1/2, GSE + LDS-3/4, and GSE + LDS-1) with the loss reweighting settings described in Section 2.3 and applied RARE to combine their predictions (GSE + RARE). Although the constituent models were trained only on the 2019–2022 period included in our GEDI training dataset, we generated wall-to-wall CHMs for 2019–2025.

To restrict the generated CHMs to the forest domain defined by the available forest type data, we used forest type maps produced by the National Institute of Forest Science (NIFoS), which are provided as polygon vector data. In these maps, forest is categorized into stocked and unstocked forests, and stocked forests are further classified into broadleaf, coniferous, and mixed forests. Unstocked forests are areas designated as forest land that are temporarily lacking tree cover due to logging or other disturbances. For spatial consistency with the CHMs, the polygon forest type maps were rasterized to a 10 m spatial resolution, and we masked the generated CHMs using only the stocked forest areas. The forest type maps are not updated annually. We therefore applied the 2019 map consistently to mask all CHMs from 2019 to 2025. Accordingly, this mask represents the forest domain in 2019 rather than annual forest status. Areas that experienced forest loss after 2019, including clearcuts, therefore remained within the mapped domain. The forest type maps are partially unavailable along sections of the border with the Democratic People’s Republic of Korea (Figure 1B) because these areas are subject to government security guidelines that restrict the release of geospatial information. Some security-restricted areas are also labeled as forest in the forest type maps even though they are not forested in reality.

To improve the reliability of the multi-year CHMs, we applied a centered simple moving average (SMA) to each pixel time series from 2019 to 2025, following the trend-aware postprocessing of Schwartz et al. (2025) (GSE Baseline + Postprocessing and GSE + RARE + Postprocessing). Because applying a uniform SMA across all pixels would smooth out abrupt height losses caused by forest disturbance, we first identified severely disturbed pixels and excluded them from the standard smoothing procedure. A year was flagged as disturbed when the height value at the preceding year exceeded the values of all subsequent years by more than 5 m to avoid short-term model artifacts. When multiple years met this criterion, the earliest was recorded as the first disturbance year, and the resulting disturbance mask was further cleaned by a 3 × 3 opening morphological filter to remove isolated false positives (Schwartz, Fogel, et al., 2025). The remaining undisturbed pixels were then classified as monotonic or non-monotonic based on the Mann–Kendall test, following the parameters in Schwartz et al. (2025). After the classification, undisturbed monotonic pixels were smoothed with a 3-year window, undisturbed non-monotonic pixels with a 5-year window. Disturbed pixels were split into pre- and post-disturbance segments at the first disturbance year, with each segment smoothed with a 3-year window. To manage the beginning and end of each time series in the SMA, we extrapolated the values for the years immediately preceding and following the series using the median slope from the Theil–Sen estimator.

## *2.5. Evaluation of the generated CHMs*

To evaluate canopy height mapping model performance, we used the MAE and balanced MAE (bMAE) as the primary metrics. All evaluation metrics were computed for GEDI RH95 between 0 and 40 m. Test samples above 40 m (512 pixels, 0.49% of the test dataset) were excluded because they were too few to yield stable bin-wise errors (17–92 pixels per 1 m bin). Following Ren et al. (2022), bMAE divides the target range into equal data intervals, computes the MAE within each non-empty sub-region, and averages the resulting errors with equal weight. We used a 1 m bin width to maintain a consistent height resolution across the bMAE calculation and the label density analyses described below. A sensitivity analysis using bin widths from 0.5 to 5 m showed that the relative model performance remained consistent across bin widths, with GSE + RARE achieving the lowest bMAE in all cases (Table A. 2). We adopted bMAE because the GEDI RH95 distribution is long-tailed: conventional MAE weights each test sample equally, so frequently observed height ranges dominate the reported error while sparsely sampled tails contribute negligibly, and a model performing well on the major distribution but poorly on the tails can still attain a low MAE.

To evaluate model performance across canopy height ranges with different training sample densities, we followed the standard shot-based evaluation protocol used in deep imbalanced regression, which partitions the target distribution into many-shot, medium-shot, and few-shot regions according to the number of training samples within each target bin (Ren et al., 2022; Yang et al., 2021). In our dataset, we divided GEDI RH95 into 1 m height bins and counted the number of training samples within each bin. For our large GEDI dataset, we defined many-shot bins as those containing more than 100,000 samples, medium-shot bins as those containing 10,000-100,000 samples, and few-shot bins as those containing fewer than 10,000 samples (Figure 2). These categories represent the sampling density of each height range in the training data rather than fixed canopy height intervals. For example, bins spanning 0-8 m and 14-25 m were classified as many-shot, bins spanning 8-14 m and 25-35 m as medium-shot, and bins above 35 m as few-shot. We manually assigned the 0-1 m bin to the many-shot subset regardless of its sample count, as this bin represents ground surface returns and belongs to the major distribution. We then computed MAE separately for each subset. This shot-based grouping was used only for evaluation and did not affect model training or inference.

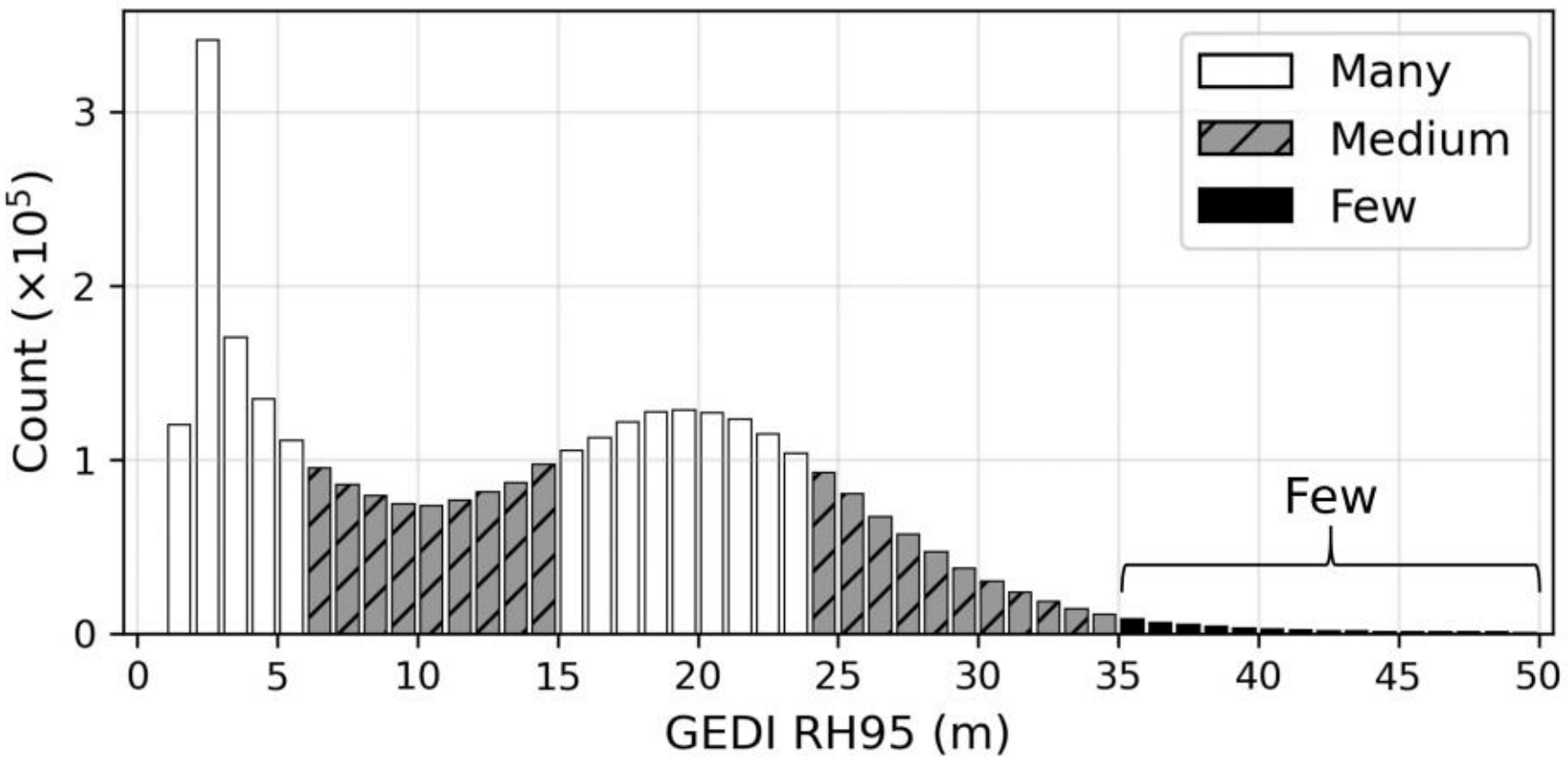

**Figure 2** Distribution of Global Ecosystem Dynamics Investigation (GEDI) relative height (RH) 95 in the training dataset and the corresponding many-shot, medium-shot, and few-shot regions used for evaluation. Each 1 m height bin was categorized according to its number of training samples: many-shot (> 100,000), medium-shot (10,000-100,000), and few-shot (< 10,000). Height bins spanning 0-8 m and 14-25 m were classified as many-shot, bins spanning 8-14 m and 25-35 m as medium-shot, and bins above 35 m as few-shot.

To assess how satellite embeddings perform as an input for canopy height mapping, we compared the GSE-based model to the model using Sentinel-2 as an input (Sentinel-2 Baseline). Sentinel-2 has been a conventional input for generating CHMs at 10 m resolution (Fayad et al., 2024; Pauls et al., 2024; Schwartz et al., 2023; Su et al., 2025). Because GSE is designed as a foundation embedding that incorporates Sentinel-2 along with additional geospatial information, this comparison is not intended as a feature-controlled ablation, but rather as an evaluation of two practically relevant input representations for canopy height mapping. For Sentinel-2, we used the harmonized L2A product provided by Google Earth Engine. We selected ten bands: blue, green, red, near-infrared, red edge 1-4, and shortwave infrared 1-2. To align with our GEDI dataset, we restricted acquisitions to April to October. We retained only images with a granule-specific cloud cover below 5% and applied the Sentinel-2 cloud mask to remove residual clouds. Finally, we generated a median composite for each year to mitigate atmospheric effects (Fayad et al., 2024). Dataset configuration and hyperparameter settings for the model training were kept consistent across both Sentinel-2 and GSE experiments.

To evaluate the generated CHM using an independent dataset not involved in model training, we prepared ALS-based CHMs. ALS data were collected over the entire Gyeonggido region from May to October 2024 (Figure A. 1). The campaign was conducted by five surveying companies over 107 flights, using three sensor models (Riegl VQ-1560 II, Riegl LMS-Q780, and Teledyne Galaxy T2000) at flying heights of 850 to 2,400 m, with a point density of at least 50 points per $m^2$. The ALS was initially generated at 25 cm resolution. Ground returns were separated from non-ground returns to construct the terrain surface, and the resulting ground classification was manually inspected and quality controlled. The canopy surface was generated at the same 25 cm resolution using the highest ALS return within each pixel, and canopy height was calculated as the difference between the canopy surface and terrain surface. To ensure comparability with the generated CHMs, we aggregated ALS to 10 m using the $95^{th}$ percentile of the corresponding pixels, following previous studies (Schwartz et al., 2023; Zhu et al., 2022). Because the ALS campaign was conducted from May to October, its acquisition period largely overlapped with the April to October GEDI observations used in this study, limiting differences associated with leaf-on and leaf-off conditions. We also evaluated three publicly available global CHMs against ALS: Potapov et al. (2021), which integrates Landsat imagery with GEDI RH95 at 30 m resolution for 2019; Lang et al. (2023), which fuses Sentinel-2 with GEDI RH98 at 10 m resolution for 2020; and Pauls et al. (2024), which combines Sentinel-1 and Sentinel-2 with GEDI RH100 at 10 m resolution for 2020. Because these global CHMs were generated for earlier years than the 2024 ALS acquisition, the comparison carries an inherent temporal mismatch.

## *2.6. Comparison of CHM and NFI height*

To compare NFI height measurements with canopy height estimates from the generated CHMs and ALS, we used the subplot-level maximum height from the 8th NFI (2021–2025) (Figure 1B-D). Both the generated CHMs and ALS were aggregated to 20 m resolution by max sampling to match the NFI plot footprint. For the nationwide comparison, each NFI plot was paired with the CHM of its corresponding measurement year, whereas ALS provided a single 2024 reference and was compared with all NFI plots within the ALS area regardless of measurement year. The nationwide comparison against the generated CHMs targeted the broadest spatial scope at which a comparable height product is available across the Republic of Korea, while ALS, the only height reference within our study area, served as an anchor that decomposes the CHM – NFI into NFI- and CHM-side error components (Figure

1D).

To perform this decomposition, we fitted four ordinary-least-squares (OLS) models, one for each component of the comparison: the CHM and NFI (nationwide and ALS region), the NFI and ALS, and the CHM and ALS height difference. Because the CHM and NFI height difference varied with terrain slope (Section 3.3), we stratified the comparison by slope, together with forest type as a known factor influencing height measurement accuracy (Stereńczak et al., 2019). In each model, slope bin (0–5°, 5–15°, 15–25°, 25–35°, 35–45°) and forest type (broadleaf, mixed, and coniferous), along with their interaction, entered as the variables of interest, while elevation in 200 m bins served as a control variable. For the CHM − NFI model, a 16-level province factor was additionally included to account for regional heterogeneity. For the NFI – ALS and CHM – ALS models, we included the time interval between the NFI or CHM data and the ALS acquisition year as a control variable to account for tree growth. We assessed the significance of each term in the OLS models using Type II analysis of variance (ANOVA) and reported partial $\eta^2$ as a measure of effect size, because the large sample sizes made p-values alone insufficient for judging the practical magnitude of each effect. To describe the slope-dependent pattern within each forest type, we computed estimated marginal means (EMMs) for each combination of slope bin and forest type, which represent the model-predicted mean difference at that combination while holding the control variables at their average distribution, so that the compared values reflect the modeled effects of slope and forest type rather than differences in elevation, survey time gap, or province.

# 3. Results

## *3.1. Performance of canopy height mapping models*

Under the input configurations evaluated in this study, the GSE Baseline outperformed the Sentinel-2 Baseline. Replacing Sentinel-2 with GSE reduced the overall MAE from 3.89 m to 3.43 m, reduced bMAE from 6.40 m to 5.46 m, and increased $R^2$ from 0.64 to 0.72 (Table 1). Across the many-shot, medium-shot, and few-shot regions defined by training sample density (Section 2.5 and Figure 2)**,** the MAEs decreased by 0.21 m, 0.85 m, and 2.17 m, respectively. The per-bin errors show this improvement across the height range (Figure 3A). From the error distributions across the many-, medium-, and few-shot regions, the gap between the Sentinel-2 Baseline and GSE Baseline widened in that order, being smallest in the many-shot region and largest in the few-shot region (Figure 3B-D). This pattern indicates that the choice of input representation also contributed substantially to performance in sparsely sampled height ranges.

Applying LDS progressively improved performance in sparsely sampled height ranges while reducing performance in densely sampled height ranges. LDS consistently reduced errors in the few-shot region, with the few-shot MAE decreasing from 12.31 m in the GSE Baseline to 9.93 m under the strongest reweighting (GSE + LDS−1) (Table 1). Correspondingly, bMAE decreased from 5.46 m to 5.23 m. The magnitude of improvement in the few-shot MAE increased with the strength of the reweighting exponent, ranging from the weakest setting (GSE + LDS−1/4) to the strongest (GSE + LDS−1). In contrast, from the GSE Baseline to GSE + LDS−1, the many-shot MAE increased from 2.58 m to 2.95 m, the overall MAE increased from 3.43 m to 3.67 m, and $R^2$ decreased from 0.72 to 0.68. These opposing changes demonstrate the trade-off between improving prediction in sparsely sampled height ranges and maintaining accuracy in densely sampled ranges.

RARE reduced the trade-off by improving performance in sparsely sampled height ranges while limiting the loss of accuracy in densely sampled ranges. Relative to the GSE Baseline, GSE + RARE reduced bMAE from 5.46 m to 5.22 m and few-shot MAE from 12.31 m to 10.67 m, while the many-shot and medium-shot MAEs increased by only 0.10 m and 0.05 m, respectively. The overall MAE increased slightly from 3.43 m to 3.49 m and $R^2$ decreased from 0.72 to 0.70. Consequently, GSE + RARE provided the best balance between MAE and bMAE among the GSE-based models (Figure 4). Although RARE did not achieve the minimum few-shot MAE obtained by the GSE + LDS−1 model, it retained substantially better performance in the many-shot and overall MAE (Table 1). Thus, RARE mitigated, but did not completely remove, the trade-off between improving sparsely sampled height ranges and maintaining accuracy in densely sampled ranges. Underestimation also remained for canopy heights above approximately 30 m (Figure 3A).

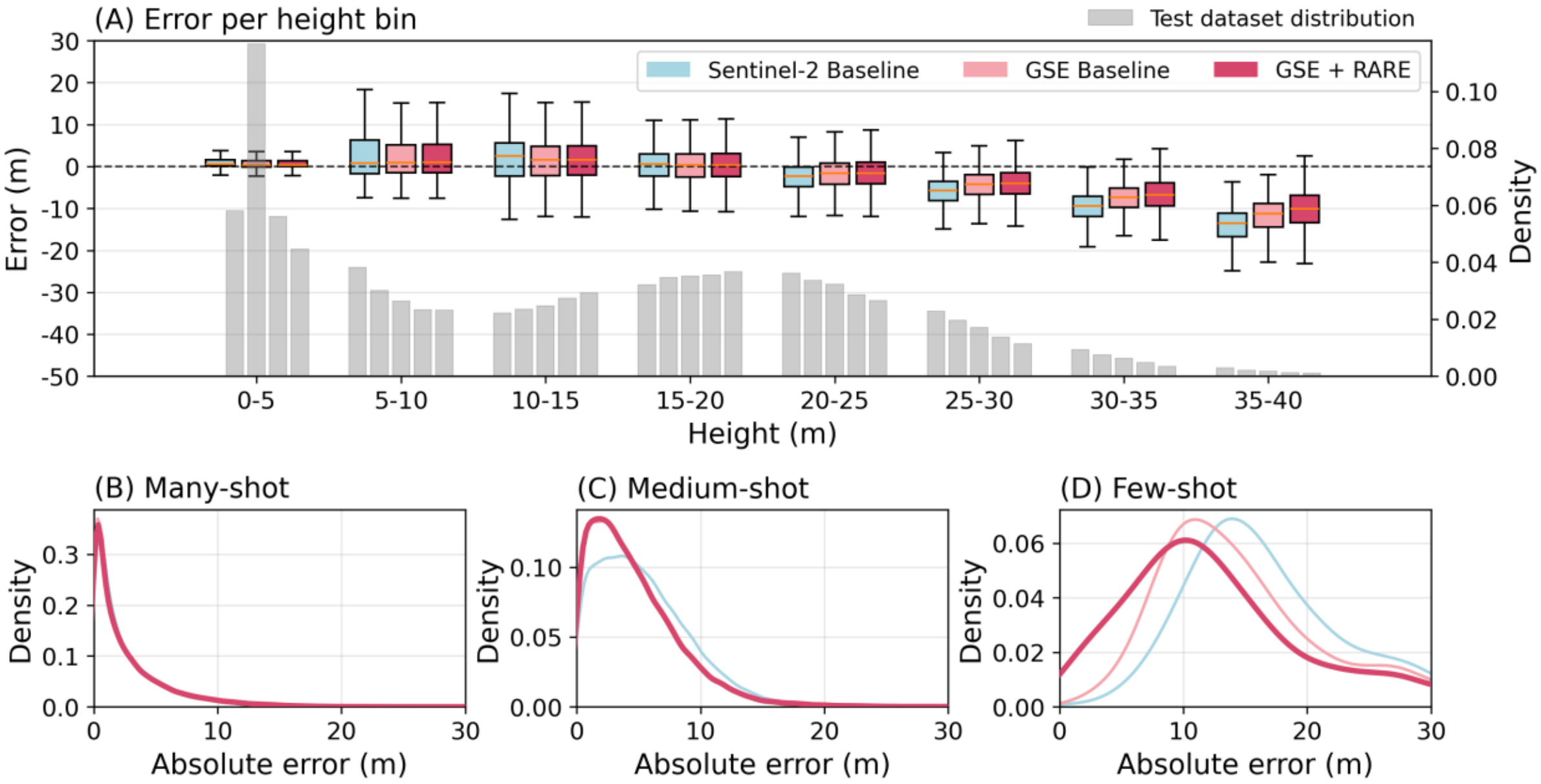

**Figure 3** Error distributions of Sentinel-2 Baseline, Google Satellite Embedding (GSE) Baseline, and GSE + Residual-corrected Adaptive Regression Ensemble (RARE) models in the Global Ecosystem Dynamics Investigation (GEDI) test dataset. (A) Prediction errors across 5 m GEDI relative height (RH) 95 bins, with the gray bars showing the test dataset distribution. (B–D) Distributions of absolute error in the (B) many-shot, (C) medium-shot, and (D) few-shot regions. In (B), the curves of the three models overlap. In (C), the curves of GSE Baseline and GSE + RARE overlap. GSE model names and their corresponding configurations are described in Section 2.4 and the Sentinel-2 model is described in Section 2.5.

**Table 1** Evaluation results of canopy height mapping models using the Global Ecosystem Dynamics Investigation (GEDI) test dataset. Bold text denotes the best performance. Google Satellite Embedding (GSE) + Residual-corrected Adaptive Regression Ensemble (RARE) was selected for the subsequent analyses. GSE model names and their corresponding configurations are described in Section 2.4 and the Sentinel-2 model is described in Section 2.5. Here, bMAE stands for the balanced mean absolute error (Section 2.5).

| **Metrics** | $\mathbf{R^2}$ | **bMAE** | **MAE** | | | |
| --- | --- | --- | --- | --- | --- | --- |
| **Shots** | **All** | **All** | **All** | **Many** | **Med.** | **Few** |
| Sentinel-2 Baseline | 0.64 | 6.40 | 3.89 | 2.79 | 5.46 | 14.48 |
| GSE Baseline | **0.72** | 5.46 | **3.43** | 2.58 | 4.61 | 12.31 |
| GSE + LDS-1/4 | 0.72 | 5.48 | 3.43 | **2.58** | 4.63 | 12.34 |
| GSE + LDS-1/2 | 0.71 | 5.29 | 3.45 | 2.66 | **4.57** | 11.38 |
| GSE + LDS-3/4 | 0.70 | 5.29 | 3.52 | 2.75 | 4.62 | 11.10 |
| GSE + LDS-1 | 0.68 | 5.23 | 3.67 | 2.95 | 4.71 | **9.93** |
| GSE + RARE | 0.70 | **5.22** | 3.49 | 2.68 | 4.66 | 10.67 |

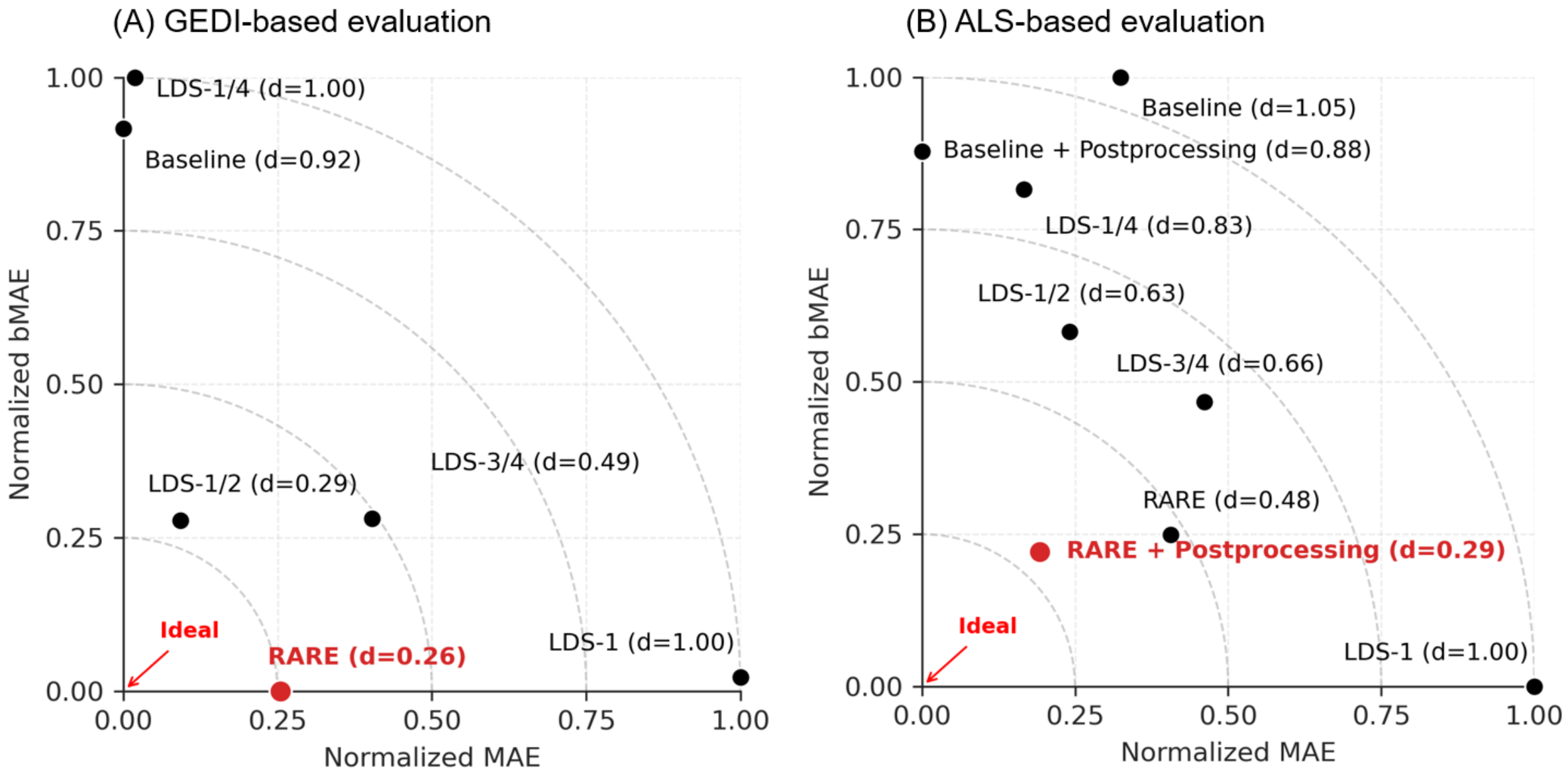

**Figure 4** Best Google Satellite Embedding (GSE)-based canopy height mapping models identified by joint consideration of mean absolute error (MAE) and balanced MAE (bMAE) (Section 2.5) under (A) Global Ecosystem Dynamics Investigation (GEDI)-based and (B) airborne laser scanning (ALS)-based evaluation. Each axis is min-max scaled to [0, 1] across the compared models, and Euclidean distance from each model to the ideal point at the origin in this normalized space is denoted as d in parentheses next to the model name. Dashed concentric quarter-circles indicate equidistant contours. Rankings remained consistent under alternative normalization schemes (z-score, robust scaling) and distance metrics (Manhattan, Chebyshev). Models with postprocessing are shown only for the ALS-based evaluation because the postprocessing was applied to the annual wall-to-wall CHM time series and was not applied to individual predictions in the GEDI test dataset. The model names and their corresponding configurations are described in Section 2.4.

The independent ALS-based evaluation reproduced the trade-off observed in the GEDI-based evaluation. Relative to the GSE Baseline, GSE + RARE markedly reduced bMAE from 11.03 to 8.92 m and few-shot MAE from 16.58 to 12.88 m, while overall, many-shot, and medium-shot MAEs remained nearly unchanged, slightly increasing only from 3.41 to 3.45 m, 3.14 to 3.18 m, and 4.09 to 4.18 m, respectively (Table 2). The same pattern remained after postprocessing: GSE + RARE + Postprocessing reduced bMAE from 10.68 to 8.84 m and few-shot MAE from 15.41 to 12.67 m relative to GSE Baseline + Postprocessing, whereas the differences in overall, many-shot, and medium-shot MAEs were only 0.09–0.10 m. $R^2$ decreased from 0.39 to 0.33 with RARE and from 0.42 to 0.37 after postprocessing, indicating that the substantial improvement in the sparsely sampled height ranges did not translate into improved global variance explanation. Because $R^2$ aggregates squared residuals across all samples, improvements in the relatively sparse few-shot region can be outweighed by small changes across the much more abundant observations in the major distribution.

Compared with the three global benchmark CHMs, GSE + RARE + Postprocessing outperformed all products across $R^2$, MAE, and bMAE. The benchmark CHMs showed negative $R^2$, MAEs of 4.83-7.47 m, and bMAEs of 11.77-16.46 m. GSE + RARE achieved an $R^2$ of 0.33, an MAE of 3.45 m, and a bMAE of 8.92 m. Postprocessing substantially improved these values to an $R^2$ of 0.37, an MAE of 3.34 m, and a bMAE of 8.84 m. The $R^2$ was relatively low compared to the GEDI-based evaluation because ALS retained finer-scale spatial patterns of canopy height than our CHM was able to fully represent (Figure 5A-C). Even so, our CHM reproduced more of the spatial pattern observed in the ALS reference than the three currently available global CHMs, which lost most of the spatial pattern observed in the ALS reference (Figure 5D-F).

**Table 2** Evaluation results of the generated canopy height maps (CHMs) and benchmark products compared to the ALS. Bold text denotes the best performance. The model names and their corresponding configurations are described in Section 2.4. Here, bMAE stands for the balanced mean absolute error (Section 2.5).

| **Metrics** | $\mathbf{R^2}$ | **bMAE** | **MAE** | | | |
| --- | --- | --- | --- | --- | --- | --- |
| **Shots** | **All** | **All** | **All** | **Many** | **Med.** | **Few** |
| GSE Baseline | 0.39 | 11.03 | 3.41 | 3.14 | 4.09 | 16.58 |
| GSE Baseline + Postprocessing | **0.42** | 10.68 | **3.25** | **2.99** | **3.93** | 15.41 |
| GSE + RARE | 0.33 | 8.92 | 3.45 | 3.18 | 4.18 | 12.88 |
| GSE + RARE + Postprocessing | 0.37 | **8.84** | 3.34 | 3.09 | 4.02 | **12.67** |
| Pauls et al. (2024) | -0.25 | 11.77 | 4.83 | 4.55 | 5.56 | 14.90 |
| Lang et al. (2023) | -0.77 | 12.39 | 5.32 | 5.32 | 7.15 | 12.97 |
| Potapov et al. (2021) | -1.96 | 16.46 | 7.47 | 6.97 | 8.37 | 28.80 |

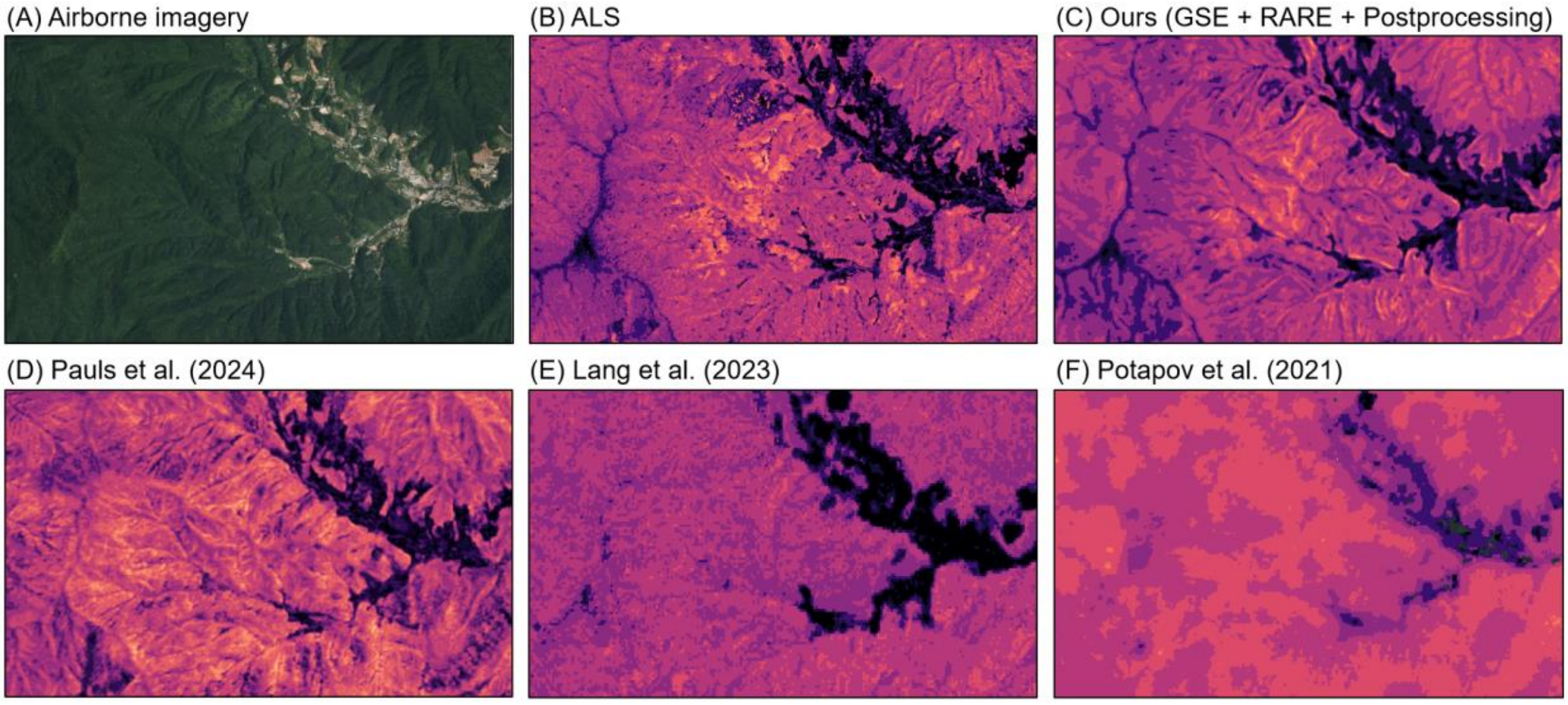

**Figure 5** Comparison of (A) airborne imagery, (B) ALS, (C) our canopy height map (CHM) and (D-F) benchmark products over the area indicated by the "Detail view" inset in Figure 1B. Details of our model (GSE + RARE + Postprocessing) are provided in Section 2.4. The CHM color scales follow those in Figure 1B-C.

### *3.2. Mechanism of RARE*

The standard deviation across constituent model predictions increased as training sample density decreased, with larger values in the few-shot region than in the many- and medium-shot regions. The few-shot region showed a broader distribution of the standard deviation across model predictions, with a pronounced upper tail relative to the other regions (Figure 6A). Consistently, the one-versus-rest ROC analysis showed the greatest separation for the few-shot region, with an AUC of 0.73, indicating that few-shot samples tended to have higher standard deviations than samples in the other two regions (Figure 6B). Overall, these results support the use of the standard deviation across constituent model predictions as a proxy for training sample sparsity in RARE.

When the standard deviation across model predictions was incorporated, the fitted RARE parameters confirmed that RARE exploited ensemble disagreement in the intended way. Non-zero $\alpha_m$ values were assigned to the Baseline, LDS−1/4, and LDS−1/2 models, which dominated the weighted mean when models agreed. Among these, LDS−1/2 also received a large $\beta_m$, contributing additionally in high-disagreement regions, as did LDS−1, which received $\alpha_m = 0$ but a comparably large $\beta_m$. In contrast, LDS−3/4 received $\alpha_m = \beta_m = 0$ and was excluded entirely, indicating that RARE discarded models offering no marginal benefit (Table 3). Beyond the adaptive regression ensemble, the residual correction term was also active ($\lambda = 2.5025$), confirming the design assumption that the adaptive regression ensemble alone may not fully eliminate systematic bias in the tail distribution.

The ablation study showed that the improvement of RARE over a simple ensemble originated from using the standard deviation across constituent model predictions ($\sigma$) to adjust the constituent model contributions and to correct residual errors (Table A. 3). RARE reduced the bMAE from 5.28 to 5.22 m and the few-shot MAE from 11.33 to 10.67 m compared with a simple average of the five constituent models. The baseline weights alone ($\alpha$ only), which were assigned to the Baseline, LDS−1/4, and LDS−1/2 models (Table 3), yielded the lowest many-shot MAE (2.58 m) but a few-shot MAE of 12.17 m, close to that of the GSE Baseline (12.31 m). Adding either of the $\sigma$-driven components to the base weights substantially reduced the tail errors: the adaptive weighting ($\alpha + \beta$) and the residual correction ($\alpha + \lambda$) reduced the few-shot MAE to 10.90 and 10.89 m and the bMAE to 5.24 and 5.25 m, respectively, while increasing the many-shot MAE by less than 0.1 m. Combining both components, as in RARE, yielded the lowest few-shot MAE, although the additional gain over either component alone was modest (0.22–0.23 m). Because all of these improvements were driven by $\sigma$, we further tested whether they depended on the pixel-level disagreement by randomly permuting $\sigma$ among pixels while keeping all parameters fixed. With the permuted $\sigma$, the bMAE and few-shot MAE reverted to 5.39 and 11.96 m, close to those of $\alpha$ only, indicating that the benefit of RARE relies on $\sigma$ identifying the pixels where the constituent models disagree.

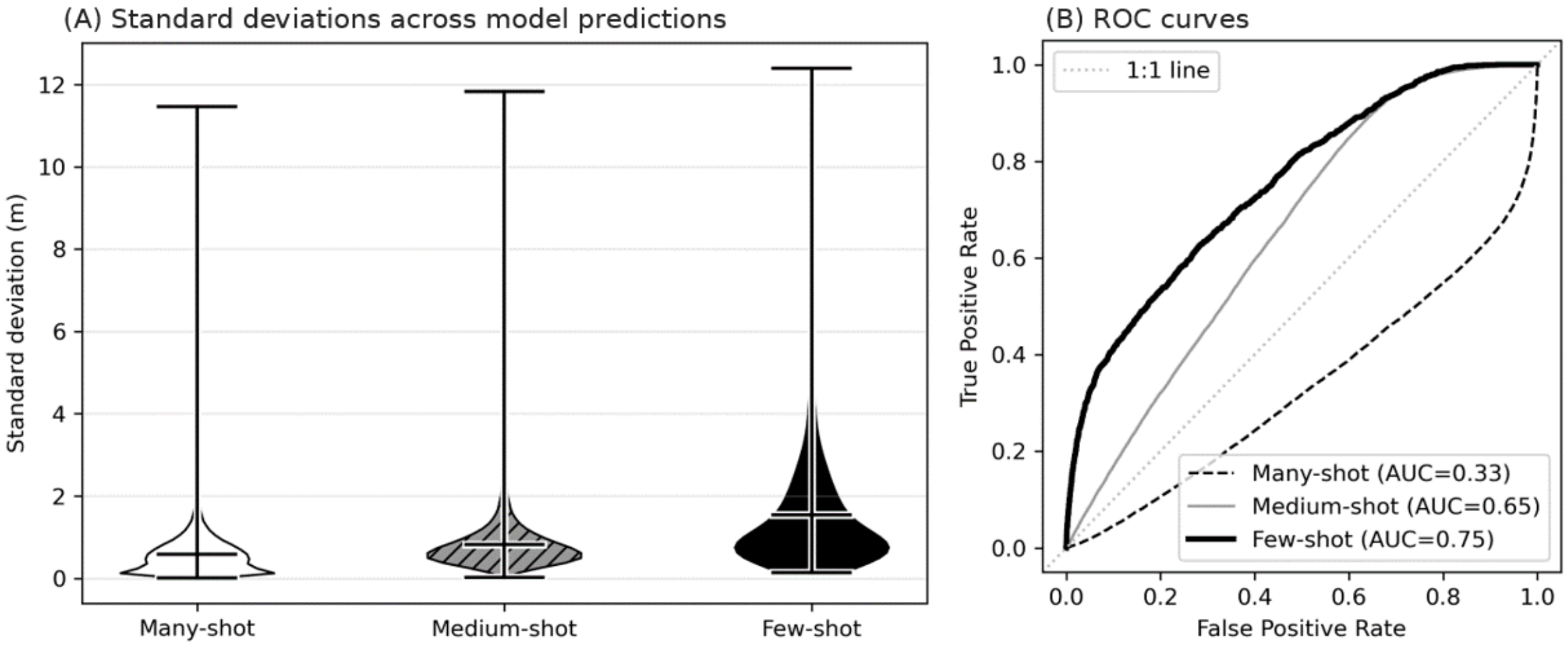

**Figure 6** (A) Distributions of the standard deviation across model predictions of many-shot, medium-shot, and few-shot regions in the Global Ecosystem Dynamics Investigation (GEDI) relative height (RH) 95 validation dataset. (B) Receiver operating characteristic (ROC) curves showing how well the standard deviation separates each region from the others, summarized by the area under the curve (AUC). For example, the few-shot AUC of 0.73 means a randomly chosen few-shot sample has a higher standard deviation than a non-few-shot sample 73% of the time. The many-shot AUC of 0.33 means the opposite, that its standard deviation tends to be lower. An AUC of 0.5 means no separation.

**Table 3** Residual-corrected Adaptive Regression Ensemble (RARE) parameters used in this study. The relative magnitudes of $\alpha_m$ and $\beta_m$ are informative rather than their absolute scale, because the weighted mean in Equation (4) is normalized by the sum of the weights. The model names and their corresponding configurations are described in Section 2.4.

| Models | GSE Baseline | GSE + LDS-1/4 | GSE + LDS-1/2 | GSE + LDS-3/4 | GSE + LDS-1 |
| --- | --- | --- | --- | --- | --- |
| $\alpha_m$ | 0.3882 | 0.3378 | 0.1342 | 0.0000 | 0.0000 |
| $\beta_m$ | 0.0000 | 0.0000 | 24.4641 | 0.0000 | 26.7771 |
| $\lambda$ | | | 2.5025 | | |
| $\theta$ | | | 1.1984 | | |
| $\tau$ | | | 2.8680 | | |

Beyond parameter fitting, the impact of RARE was visually evident in the per-pixel prediction patterns. The GSE Baseline began to saturate at around 30 m, systematically underestimating tall forests above this height (Figure 7A). Applying RARE resolved this saturation, with predictions following the 1:1 line more closely throughout the upper tail (Figure 7B). This improvement was reflected quantitatively in the reduced bMAE (5.46 m to 5.22 m) and bias (−0.20 m to 0.03 m).

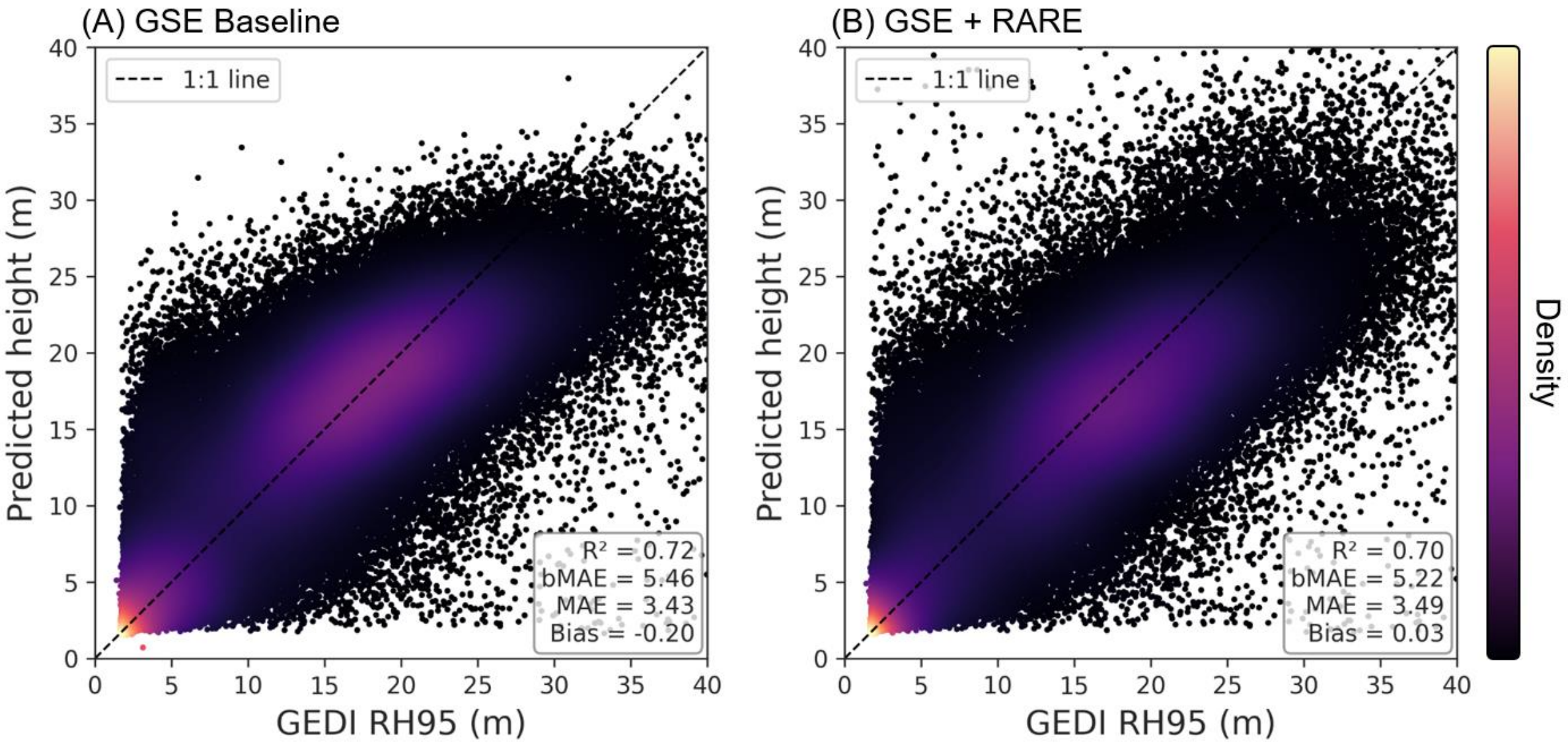

**Figure 7** Per-pixel agreement between predicted canopy height and Global Ecosystem Dynamics Investigation (GEDI) relative height (RH) 95 in the test dataset for (A) Google Satellite Embedding (GSE) Baseline and (B) GSE + Residual-corrected Adaptive Regression Ensemble (RARE). The model names and their corresponding configurations are described in Section 2.4. Here, bMAE stands for the balanced mean absolute error (Section 2.5).

### *3.3. CHM and NFI height differences and their decomposition against ALS*

The difference between CHM and NFI heights exhibited a spatial pattern across the Republic of Korea, with CHM exceeding NFI heights more strongly over mountainous regions (Figure 8A). Province-level distributions showed that this deviation between CHM and NFI heights widened in mountainous provinces (Figure 8B; Figure A. 1). The CHM–NFI difference increased monotonically with both slope and elevation (Kruskal–Wallis $p < 0.001$ for both), and the association was stronger for slope ($\eta^2 = 0.162$) than for elevation ($\eta^2 = 0.138$; Figure 8C). At the province level, the largest differences occurred in the most mountainous provinces (Figure 8D; Figure A. 1).

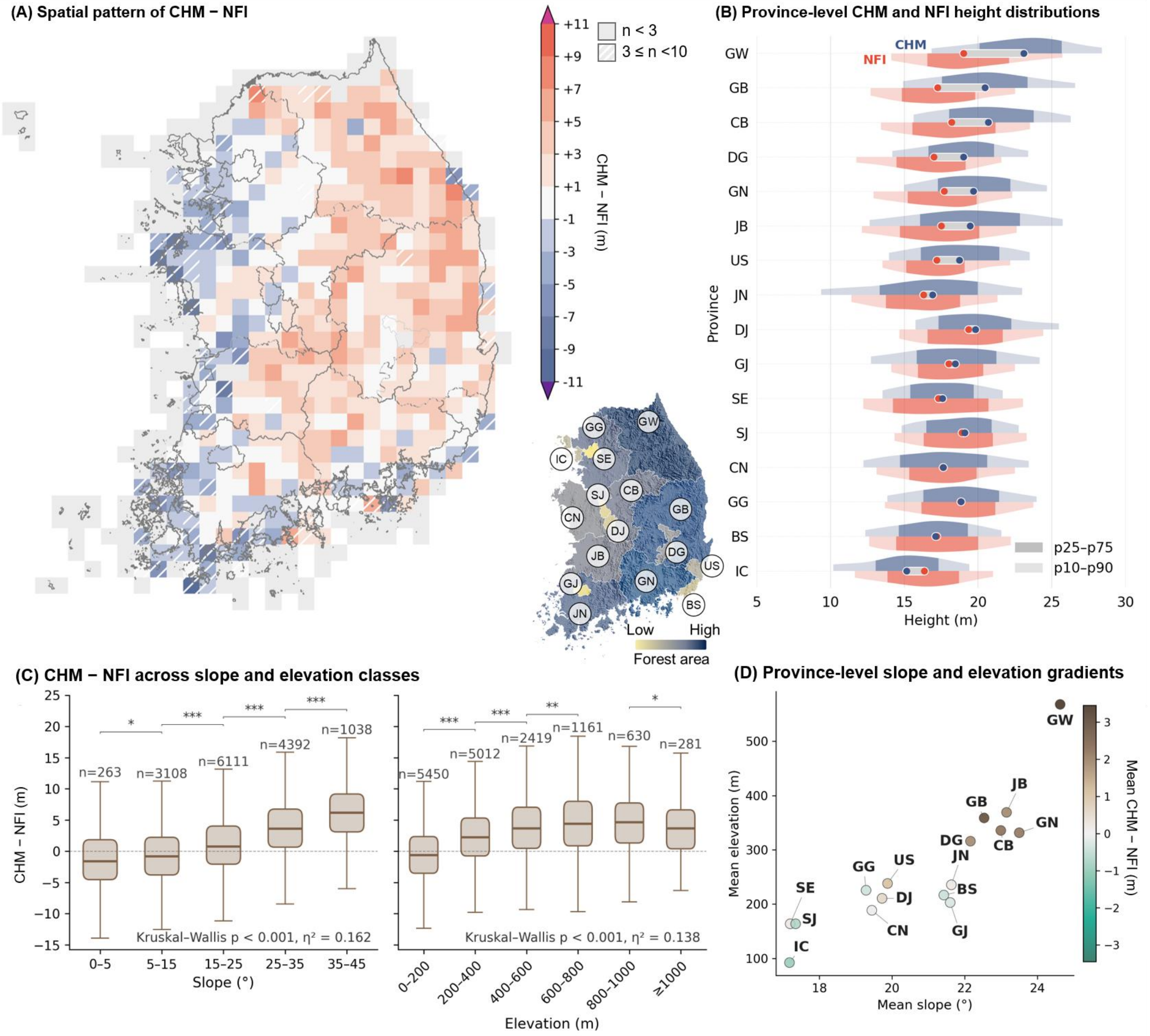

**Figure 8** Comparison of canopy height map (CHM) (Google Satellite Embedding (GSE) + Residual-corrected Adaptive Regression Ensemble (RARE) + Postprocessing) and National Forest Inventory (NFI) subplot-level maximum heights across the Republic of Korea. (A) Spatial pattern of CHM–NFI height differences, aggregated to 15 km grid cells for visualization. Grid cells with fewer than 3 plots are shaded in gray and between 3 and 10 plots are hatched. (B) Province-level distributions of CHM and NFI heights, ordered from largest to smallest mean CHM–NFI difference. (C) Plot-level CHM and NFI height differences across slope (left) and elevation (right) classes. Overall differences among classes were assessed with the Kruskal–Wallis test (shown in each panel), and adjacent classes were compared using two-sided Mann–Whitney U tests with Holm correction for multiple comparisons. Brackets and asterisks denote significant pairwise differences (*$p < 0.05$, **$p < 0.01$, ***$p < 0.001$). Non-significant pairs are not marked. (D) Province-level relationship between mean slope, mean elevation, and mean of CHM and NFI height difference.

In the comparison against the independent ALS reference, both NFI and CHM underestimated heights relative to ALS, but their slope dependence differed in direction (Figure 9A). The NFI underestimation increased with slope, whereas the CHM underestimation lessened with slope, so that the two diverged as slope increased. Stratifying by forest type revealed that the NFI underestimation was concentrated in broadleaf forests and intensified with slope, whereas coniferous forests showed no clear slope-dependent trend. Mixed forests showed an intermediate trend between broadleaf and coniferous forests (Figure 9B). In contrast, the CHM error varied with slope but differed little among forest types (Figure 9C). The slope-dependent CHM and NFI height difference pattern appeared broadly similar between the nationwide dataset and the ALS region subset (Figure 9D).

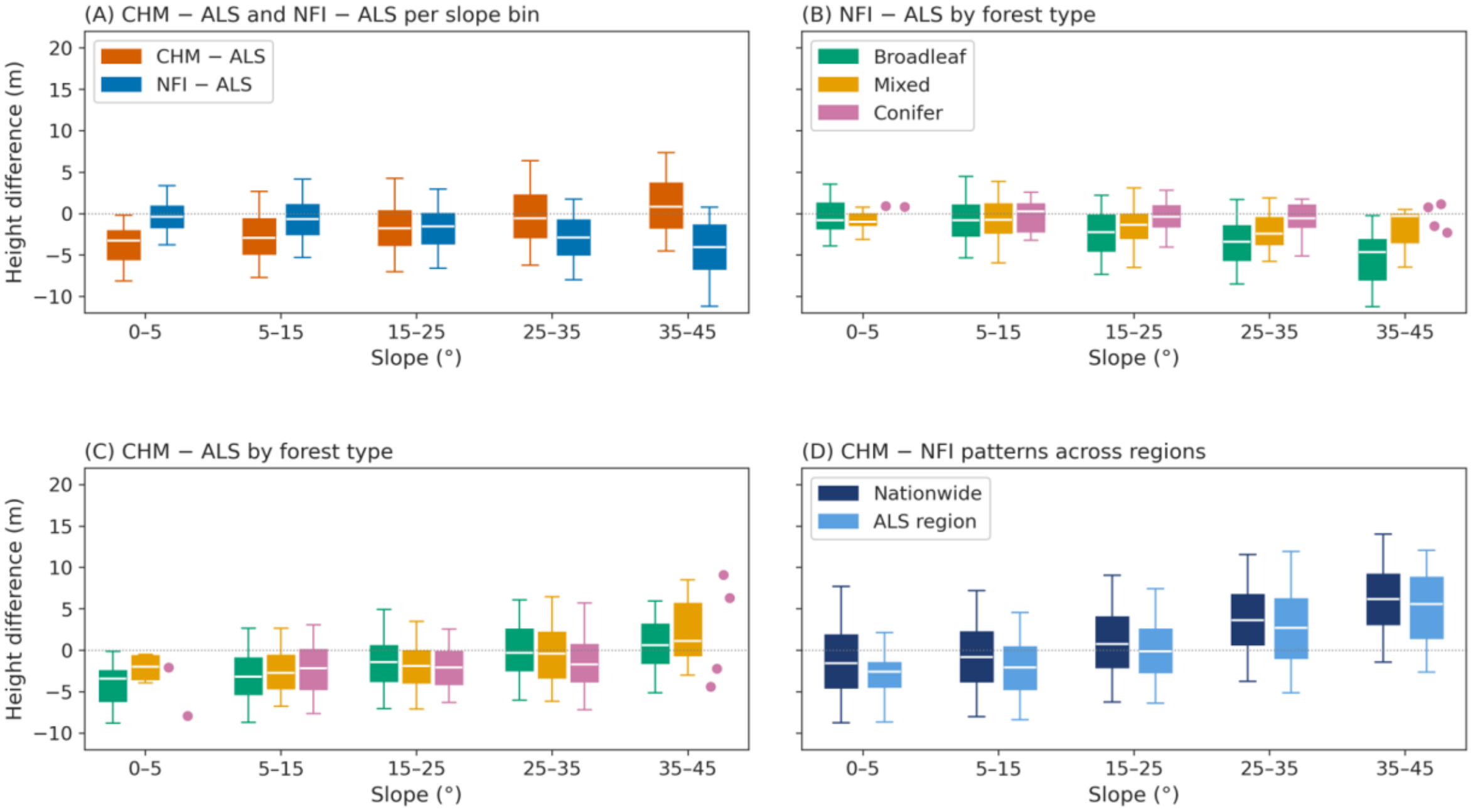

**Figure 9** Slope-dependent errors of canopy height map (CHM) and National Forest Inventory (NFI) relative to airborne laser scanning (ALS), stratified by slope bin and forest type. (A) Height differences of CHM and ALS and NFI and ALS across slope bins. (B) NFI and ALS height difference and (C) CHM and ALS height difference by forest type (broadleaf, mixed, coniferous) across slope bins. (D) CHM and NFI height difference across slope classes for the nationwide dataset and the ALS region subset, comparing the slope-dependent pattern between the full study area and the ALS-covered region.

The model-adjusted CHM and NFI height difference increased with slope in both the nationwide and ALS region datasets for broadleaf and mixed forests (Figure 10A). Although the magnitude of the CHM – NFI varied between the two datasets, the pattern of CHM and NFI height difference with slope was similar. In contrast, coniferous forests showed different slope-dependent CHM and NFI height difference patterns between the nationwide and ALS region datasets.

Decomposing the CHM and NFI height difference against the independent ALS reference showed that the NFI bias depended on forest type while the CHM bias did not. In broadleaf forests, the NFI and ALS height difference became increasingly negative with slope, reaching −4.8 m at 35-45° (Figure 10B). Mixed forests showed a weaker but similar trend of intensifying underestimation from the 5-15° to the 25-35° classes, while the 0-5° and 35-45° classes contained few plots ($n = 6$ and 7, respectively). Coniferous forests showed little slope-dependent NFI bias, remaining near −0.4 m across the 5-45° classes, while the 0-5° and 35-45° classes contained few plots ($n = 2$ and 4, respectively). The CHM and ALS height difference, by contrast, showed no significant dependence on forest type, either as a main effect ($p = 0.576$) or in its interaction with slope ($p = 0.069$), whereas the NFI and ALS height difference depended strongly on forest type (forest type partial $\eta^2 = 0.0330$, $p < 0.001$; slope × forest type interaction partial $\eta^2 = 0.0148$, $p = 0.016$) (Table 4; Figure 10B, C). The time interval between the NFI or CHM data and the ALS acquisition had no significant effect on either the NFI − ALS ($p = 0.227$, partial $\eta^2 = 0.0012$) or the CHM − ALS height difference ($p = 0.134$, partial $\eta^2 = 0.0018$), and including it left the slope × forest type interaction of the NFI − ALS model unchanged (Table 4). This slope-dependent pattern was not specific to the height statistics. When the ALS maximum was replaced by the $95^{th}$ or $90^{th}$ percentile, with or without applying the same percentile to the measured NFI tree heights, and when the comparison was restricted to the 0.04 ha subplot circle, the broadleaf NFI − ALS difference still decreased with slope to between −2.5 and −4.4 m at 35-45°, whereas the coniferous difference remained between −1.0 and +1.2 m across the 5-45° classes (Figure A. 3).

Across the nationwide dataset, the CHM and NFI height difference in broadleaf forests became clearly larger beginning with the 15–25° slope class (Figure 10A). We therefore used 15° slope as a descriptive threshold for summarizing the slope-dependent pattern. Above this threshold, the ALS-based decomposition showed that the widening CHM and NFI height difference was attributable mainly to increasing NFI underestimation. On terrain steeper than 15°, the NFI underestimation relative to ALS intensified progressively with slope (−2.2 m, −3.1 m, and −4.8 m in the 15-25°, 25-35°, and 35-45° classes), while the CHM underestimation over the same classes was smaller and lessened with slope (−1.5 m, −0.4 m, and −0.7 m). Because the NFI underestimation increased with slope far more than the CHM bias did, the widening CHM and NFI height difference was driven mainly by the slope-dependent increase in NFI underestimation. Broadleaf forests above this 15° threshold account for 39.9% of the national forest area (Figure 10D).

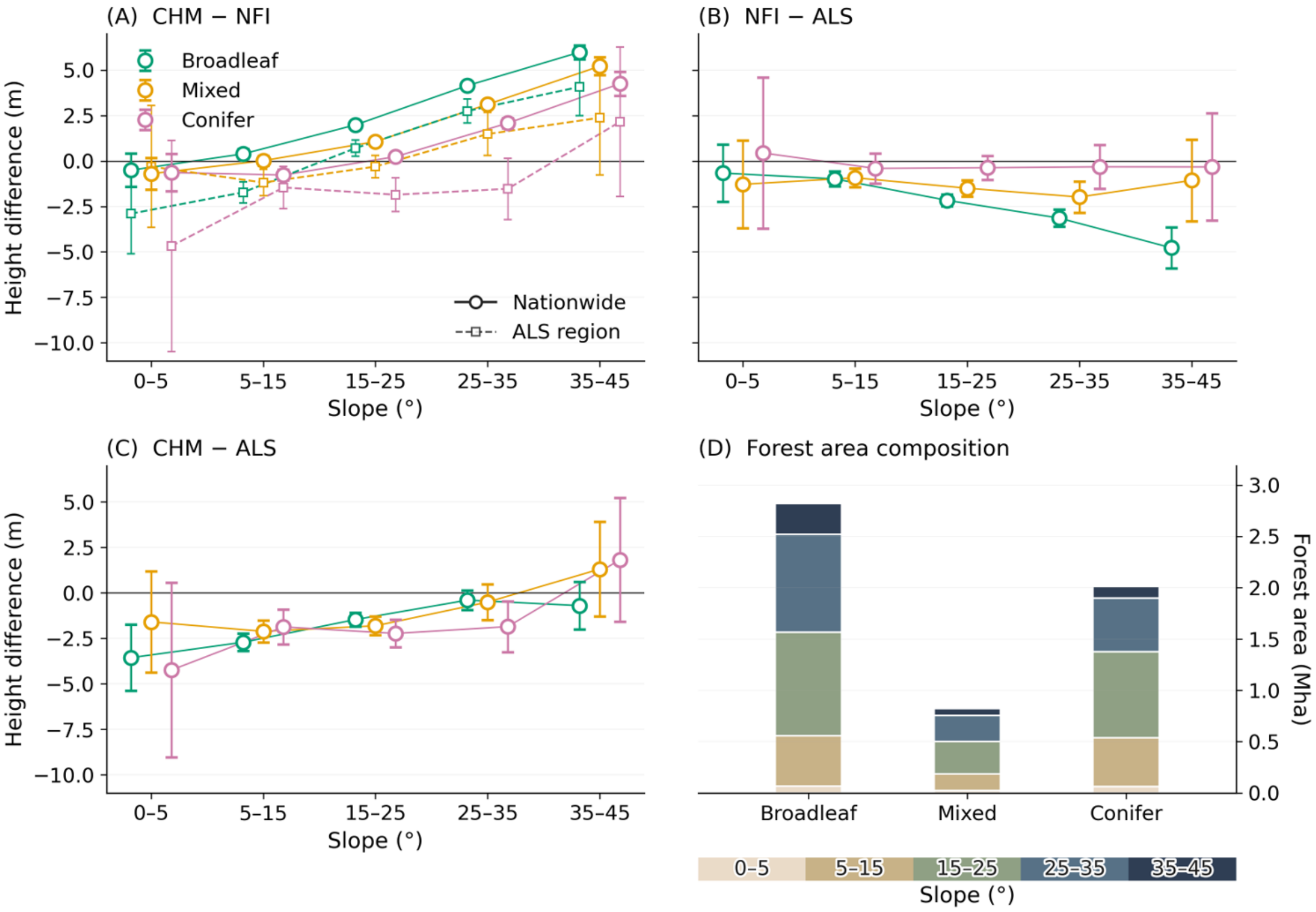

**Figure 10** Model-adjusted height differences by slope and forest type, decomposing the canopy height map (CHM) and National Forest Inventory (NFI) height difference into CHM- and NFI-side components relative to airborne laser scanning (ALS) (refer to Section 2.6 for the modeling details). Height differences in (A-C) are the estimated marginal means (EMMs) of (A) CHM – NFI, (B) NFI – ALS, and (C) CHM – ALS across slope bins for broadleaf, mixed, and coniferous forests, obtained from ordinary-least-square (OLS) models with slope bin, forest type, and their interaction as variables of interest. Elevation was included as a control variable in all models, time interval

was included in (B-C) and a 16-level province factor was additionally included in (A). In (A), the plot counts shown for (A) correspond to the nationwide model, whereas the ALS region CHM – NFI model uses the same plots as (B) and (C). Error bars denote 95% confidence intervals. (D) Forest area composition by forest type and slope bin across the Republic of Korea.

**Table 4** Type II analysis of variance (ANOVA) results for the four ordinary-least-squares (OLS) models decomposing height differences. In each model, slope and forest type and their interaction are the variables of interest, with elevation (and province for the canopy height map (CHM) − National Forest Inventory (NFI) nationwide model) as control variables. Partial $\eta^2$ indicates the relative contribution of each term. Because sample sizes differ by design, F-statistics (F) are not comparable across models, whereas partial $\eta^2$ provides a sample-size-independent measure. Here, df stands for the degrees of freedom.

| Source | df | F | p-value | Partial $\eta^2$ |
|---|---|---|---|---|
| **CHM − NFI nationwide model (n = 14,912)** | | | | |
| Slope | 4 | 398.3 | <0.001 | 0.0967 |
| Forest type | 2 | 154.8 | <0.001 | 0.0204 |
| Slope × forest type | 8 | 2.4 | 0.013 | 0.0013 |
| Elevation (control) | 5 | 118.1 | <0.001 | 0.0382 |
| Province (control) | 15 | 26.1 | <0.001 | 0.0257 |
| **CHM − NFI Gyeonggido model (n = 1,277)** | | | | |
| Slope | 4 | 28.8 | <0.001 | 0.0840 |
| Forest type | 2 | 14.0 | <0.001 | 0.0218 |
| Slope × forest type | 8 | 3.2 | 0.016 | 0.0196 |
| Elevation (control) | 5 | 27.1 | <0.001 | 0.0972 |
| **NFI − ALS model (n = 1,277)** | | | | |
| Slope | 4 | 13.0 | <0.001 | 0.0398 |
| Forest type | 2 | 21.0 | <0.001 | 0.0330 |
| Slope × forest type | 8 | 2.4 | 0.016 | 0.0148 |
| Elevation (control) | 5 | 7.5 | <0.001 | 0.0288 |
| Time interval | 1 | 1.5 | 0.227 | 0.0012 |
| **CHM − ALS model (n = 1,277)** | | | | |
| Slope | 4 | 11.5 | <0.001 | 0.0354 |
| Forest type | 2 | 0.6 | 0.576 | 0.0009 |
| Slope × forest type | 8 | 1.8 | 0.069 | 0.0115 |
| Elevation (control) | 5 | 17.7 | <0.001 | 0.0657 |
| Time interval | 1 | 2.3 | 0.134 | 0.0018 |

# 4. Discussion

## *4.1. Importance of tail-aware canopy height mapping*

The value of RARE should be understood in relation to the downstream task. RARE was not designed simply to maximize accuracy across the entire height distribution (Figure 4), but to reduce saturation in the tail distribution (Figure 7) where optical- or radar-based canopy height models trained with GEDI observations tend to lose sensitivity (Lang et al., 2023; Pauls et al., 2024; Potapov et al., 2021). Although we mitigated the inherent trade-off of accuracy across the major and tail portions of the height distribution (Lim et al., 2025; Ren et al., 2022; Yang et al., 2021), we could not completely remove this trade-off (Table 1). Thus, whether this trade-off is worthwhile depends on the application of the CHM. For applications primarily concerned with average accuracy of CHMs, a small gain in the tail distribution may not always justify the use of RARE. However, accurately capturing the upper tail becomes more important when canopy height is connected to carbon stock estimation (Section 4.2). For example, in NGHGI frameworks, NFI plot-level carbon stocks are often aggregated within reporting units such as regions, forest types, or species groups (IPCC, 2006). In such aggregation, the influence of upper-tail plots depends not only on their frequency in the national sample, but also on their representation within each reporting unit and the magnitude of their carbon stocks. Thus, plots that are rare nationally can still matter for carbon stock estimates if they make up a non-negligible fraction of a reporting unit or contain disproportionately large carbon stocks, as a few large trees can dominate stand-level carbon stock (Keith et al., 2009; Mildrexler et al., 2020; Slik et al., 2013).

## *4.2. Propagation of NFI height underestimation to carbon stock estimation*

An underestimation in a few measured trees can propagate to other trees whose heights were not measured. Because tree height is measured only for a subset of trees within NFI plots (Section 2.1), the heights of the other trees are predicted using DBH, which is measured for all trees in the plot. This is a common forest inventory design: height-DBH allometric equations are calibrated from trees with paired DBH and height measurements and then used to predict heights for trees without measured height (Gollob et al., 2018; Mehtätalo et al., 2015). Therefore, when measured NFI tree heights are biased low, as identified in this study (Figure 9B), height-DBH allometric equations calibrated from those measurements are likely to produce height predictions biased low when applied to the full NFI tree list.

Erroneous tree height measurements in NFI propagate to carbon stock through the stem volume calculation. For the NFI tree carbon stock of the Republic of Korea, stem volume is calculated from DBH and height using Kozak taper equations (Kozak, 1988), and the resulting stem volume is then converted to tree carbon stock using conversion factors such as basic wood density, biomass expansion factors, root-to-shoot ratios, and carbon fractions (Lee et al., 2018, 2019; Shin et al., 2022). An error in tree height therefore produces an error in the estimated stem volume, which carries directly into the tree carbon stock, since the remaining conversion steps are simple multiplications by these factors. Such propagation of tree height error into downstream estimates is not unique to the Korean NFI, but has also been reported in other inventory systems, such as the Austrian NFI, New Zealand forests, and the U.S. FIA (Berger et al., 2014; Holdaway et al., 2014; Westfall & Patterson, 2007). We did not quantify the resulting impact on carbon stock estimates in this study, and therefore limit our interpretation to the potential propagation of height underestimation rather than its magnitude.

## *4.3. Interpreting the mechanisms and attribution of NFI height bias*

The forest type-dependent component of the NFI height bias is consistent with known limitations of field-based tree height measurement. Field-based tree height measurements require the observer to identify the treetop and maintain a clear sightline, which is difficult when the crown structure is complex (Andersen et al., 2006; De Petris et al., 2022; Larjavaara & Muller-Landau, 2013). This provides a plausible explanation for why NFI height underestimation was concentrated in broadleaf forests in our results (Figure 9B), as a previous study has shown that conventional field measurements can underestimate tree height in broadleaf crowns (Jurjević et al., 2020). Coniferous crowns, by contrast, may present a more distinct apical structure, and the near-zero bias in NFI height observed in coniferous forests (Figure 10B) is consistent with lower ambiguity in treetop identification. Terrain slope can further exacerbate uncertainty in field-based height measurements. Conventional trigonometric height measurements estimate tree height from the measured distance to the tree and the angles to the crown top and stem base. When a tree leans or the crown top is horizontally offset from the stem, the horizontal distance to the stem may differ from that to the actual crown top, introducing height error if this geometry is not properly accounted for (Bragg, 2008). Consistently, Stereńczak et al. (2019) identified terrain slope as one of the major topographic factors affecting the accuracy of field-based tree height measurements and found that field measurements were underestimated for most of the species examined. Thus, the difficulty of identifying the crown top in broadleaf forests may be further compounded by slope-related measurement geometry on steep terrain.

The ALS-based decomposition may also be affected by differences in how NFI and ALS represent plot-level maximum height. In the NFI, a tree contributes to the plot-level maximum height if its stem is located within the plot, whereas in ALS and our CHM, the plot maximum is determined by the location of the canopy maximum within the spatial support. These locations can differ from the stem location when tree lean or asymmetric crown geometry displaces the crown apex from the stem, and the effect may become more pronounced on steep terrain. In ALS-derived CHMs, height normalization may further alter the apparent location or height of the canopy maximum because different parts of a crown can be referenced to different ground elevations on a slope (Khosravipour et al., 2015). Thus, although both ALS and our CHM were aggregated to 20 m by max sampling before comparison with NFI, some residual mismatch may remain when the stem and canopy maximum are represented at different locations, particularly near plot boundaries or on steep terrain.

Our attribution of the widening CHM – NFI difference to increasing NFI underestimation would change only if ALS had a sufficiently large slope-dependent bias. Several studies in steep or mountainous forests have reported slope-related ALS tree-height errors on the order of approximately 1–2 m (Takahashi et al., 2005; Khosravipour et al., 2015). Errors of this magnitude would be insufficient to account for the several-meter NFI − ALS underestimation observed in broadleaf forests in our study (Figure 10B, C; Table 4), supporting our interpretation that increasing NFI underestimation was the primary contributor to the widening CHM – NFI difference. Nevertheless, because ALS is not error-free, the magnitudes of NFI – ALS and CHM – ALS should be interpreted relative to the ALS reference rather than as exact estimates of the absolute errors in NFI and our CHM (Figure 10B, C).

## *4.4. Modeling underrepresented ranges in deep imbalanced regression*

Intuitive strategies for improving prediction of extreme cases include: (1) enriching the input features to provide stronger and more generalizable signals for extremes and (2) increasing the number of extreme training samples so that the model encounters extreme cases more often during training. In this study, we tested the first strategy by using GSE as an input dataset. We tested the second strategy by applying LDS, a reweighting-based technique that encourages learning from rare extremes in a manner similar to increasing their sample frequency (Yang et al., 2021). Both strategies improved model performance, as reflected by reduced few-shot MAE when moving from Sentinel-2 inputs to GSE inputs and when applying LDS (Table 1). The benefit of using richer input information is consistent with previous canopy height mapping studies, which reported progressively improved map quality (Figure 5D-F) when moving from Landsat-based inputs to Sentinel-2 and multi-sensor combinations (e.g., Sentinel-1 and Sentinel-2) (Lang et al., 2023; Pauls et al., 2024; Potapov et al., 2021). In GSE, this richer representation includes elevation information that provides terrain context related to slope, together with optical, SAR, LiDAR, thermal, climate, and other information (Brown et al., 2025). Because these sources are integrated into a single embedding, the improvement from GSE should be interpreted as the effect of the combined representation rather than attributed to elevation or any other individual source. For LDS, we confirmed the previously reported trade-off, where improved performance for extreme cases comes at the cost of reduced accuracy in the dominant portion of the distribution (Yang et al., 2021), implying that completely separating noise fitting from learning stable patterns for extreme cases remains challenging in practice.

Employing multiple models is a simple and robust solution to the trade-off described above. For example, one model can specialize in the dominant portion of the distribution, while another model can specialize in rare extreme cases. This strategy still faces a practical limitation at inference time because remote sensing applications require a clear rule for selecting which model to apply to each pixel, yet we typically do not know in advance whether a given pixel belongs to the extreme tail of the distribution. In this sense, RARE addresses this limitation by training multiple models with different LDS strengths so that extreme pixels yield larger variation across model predictions (Figure 6), and by using this variation as a gating signal to combine specialized models during inference without requiring prior knowledge of whether a pixel belongs to the tail. This advantage comes with additional computational cost, because RARE requires training and applying five constituent models rather than a single model.

A related approach that shares the motivation of RARE is UVOTE (Jiang et al., 2024), which addresses deep imbalanced regression by training multiple models with reweighting applied at different magnitudes and using uncertainty to guide their combination. In UVOTE, the model is trained using a negative log-likelihood (NLL) loss, which enables the model to predict uncertainty together with the target estimate (Amini et al., 2020; Lang et al., 2023). Unlike RARE, UVOTE relies on the NLL-based uncertainty estimate as a decision signal for selecting among multiple model predictions (Jiang et al., 2024). However, our external experiments using NLL loss showed that the predicted uncertainty did not exhibit a consistent relationship with few-shot performance across different reweighting magnitudes, as the strongest reweighting setting did not yield the lowest uncertainty for extreme cases (Figure A. 4).

## 5. Conclusion

The reliability of NFI height measurements has rarely been examined at the national scale for lack of an independent, spatially continuous reference. To provide one, we developed RARE, a tail-aware ensemble approach that yields reliable CHMs across the Republic of Korea. Using these CHMs, we revealed that NFI underestimates the height of broadleaf forests on sloped terrain, with the magnitude of underestimation intensifying as slope increases. Although we could not fully constrain the mechanism behind this underestimation, the existence of such a consistent nationwide pattern is worth reporting, given that a wide range of forestry applications rely on NFI data. Overall, this study implies that the quality of NFI height measurements deserves careful assessment in countries with mountainous forests, where the same slope-dependent underestimation could plausibly arise. Such assessments would in turn highlight the value of wall-to-wall canopy height mapping as an independent reference for evaluating field inventories, while RARE offers a way to mitigate a blind spot in such CHMs.

## CRediT authorship contribution statement

**Tackang Yang**: Conceptualization, Data curation, Formal analysis, Investigation, Methodology, Validation, Visualization, Writing – original draft, Writing – review & editing. **Youngryel Ryu**: Conceptualization, Data curation, Funding acquisition, Methodology, Project administration, Resources, Supervision, Writing – review & editing. **Philippe Ciais**: Conceptualization, Data curation, Methodology, Project administration, Resources, Supervision, Writing – review & editing. **Changhyun Choi**: Formal analysis, Investigation, Methodology, Supervision, Writing – review & editing. **Ibrahim Fayad**: Conceptualization, Methodology, Supervision, Writing – review & editing. **Yang Su**:

Conceptualization, Methodology, Resources, Supervision. **Yunsoo Nam**: Formal analysis, Investigation, Writing – review & editing. **Hee Han**: Resources, Supervision, Writing – review & editing. **Joong-Hoon Shin**: Formal analysis, Resources, Writing – review & editing. **Sungchan Jeong**: Methodology, Supervision, Writing – review & editing. **Jooseo Lee**: Formal analysis, Investigation, Writing – review & editing. **Gahyeon Lim:** Formal analysis, Investigation. **Youngkeun Song**: Supervision, Writing – review & editing. **Han-Soo Kim**: Supervision, Writing – review & editing.

# Data availability

The annual canopy height maps for 2019-2025 generated in this study, including the GSE Baseline + Postprocessing and GSE + RARE + Postprocessing products, are publicly available as Google Earth Engine assets for use in subsequent research. The GSE Baseline + Postprocessing and GSE + RARE + Postprocessing products are available under the asset IDs ‘projects/ee-tackangyang/assets/Skorea-height-map-baseline’ and ‘projects/ee-tackangyang/assets/Skorea-height-map-RARE’, respectively. The GSE and Sentinel-2 data used as model inputs are available from the Google Earth Engine Data Catalog under the dataset IDs ‘GOOGLE/SATELLITE_EMBEDDING/V1/ANNUAL’ and ‘COPERNICUS/S2_SR_HARMONIZED,’ respectively. The Copernicus GLO-30 digital elevation model is also available from the Google Earth Engine Data Catalog under the dataset ID ‘COPERNICUS/DEM/GLO30_2024_1’. GEDI L2A data are publicly available from the NASA LP DAAC. The global canopy height maps used for benchmarking are available from the sources described in Potapov et al. (2021), Lang et al. (2023), and Pauls et al. (2024). The NFI, ALS, and forest type data used in this study are not publicly redistributed by the authors. Information regarding data access may be obtained from the corresponding author.

# Declaration of competing interest

The authors declare that they have no known competing financial interests or personal relationships that could have appeared to influence the work reported in this paper.

# Acknowledgments

This study was supported by the Technology Development Project for Creation and Management of Ecosystem based Carbon Sinks (202300218237) through the Korea Environmental Industry & Technology Institute (KEITI) funded by the Ministry of Climate, Energy and Environment, and the National Research Foundation of Korea (RS-2024-00348585). This research was conducted using the database of the 2025 Gyeonggi-do Climate Platform.

# Appendix

## Tables

**Table A. 1** Agreement between Global Ecosystem Dynamics Investigation (GEDI) relative height (RH) metrics (RH95, RH98, RH100) and airborne laser scanning (ALS) across the forested area. The ALS reference is the definition-matched percentile of 25 cm pixels (RH95 and $95^{th}$ percentile, RH98 and $98^{th}$ percentile, RH100 and maximum aggregation) within the ALS aggregation window. ALS aggregation windows are either a 10 × 10 m grid cell or the 25 m GEDI footprint (12.5 m radius circle). GEDI geolocation error is not corrected. Bold text denotes the best performance. MAE and RMSE refer to the mean absolute error and root mean squared error.

| **ALS aggregation window** | **10 × 10 m grid cell** | | | **25 m GEDI footprint** | | |
| --- | --- | --- | --- | --- | --- | --- |
| **Metrics (m)** | **Bias** | **MAE** | **RMSE** | **Bias** | **MAE** | **RMSE** |
| GEDI RH95 | **0.73** | **4.74** | **6.61** | **-0.36** | **4.61** | **6.38** |
| GEDI RH98 | 1.84 | 5.03 | 7.03 | 0.49 | 4.75 | 6.62 |
| GEDI RH100 | 3.20 | 5.57 | 7.63 | 1.21 | 4.97 | 6.90 |

**Table A. 2** Sensitivity of balanced mean absolute error (bMAE; Section 2.5) to the bin width used for its calculation. Values were recalculated using the same Global Ecosystem Dynamics Investigation (GEDI) test dataset in Table 1 while varying the equal-width bin size. Bold text denotes the best performance.

| **Metrics** | **bMAE** | | | |
| --- | --- | --- | --- | --- |
| **Bin width (m)** | **0.5** | **1** | **2.5** | **5** |
| GSE Baseline | 5.50 | 5.46 | 5.29 | 5.19 |
| GSE + LDS-1/4 | 5.52 | 5.48 | 5.31 | 5.21 |
| GSE + LDS-1/2 | 5.33 | 5.29 | 5.13 | 5.04 |
| GSE + LDS-3/4 | 5.33 | 5.29 | 5.14 | 5.05 |
| GSE + LDS-1 | 5.29 | 5.23 | 5.09 | 5.02 |
| GSE + RARE | **5.26** | **5.22** | **5.07** | **4.99** |

**Table A. 3** Ablation of the Residual-corrected Adaptive Regression Ensemble (RARE) components evaluated on the Global Ecosystem Dynamics Investigation (GEDI) test dataset. The upper three rows are repeated from Table 1 for comparison. Here, $\alpha$, $\beta$, and $\lambda$ denote the baseline weights, adaptive weighting parameters, and residual correction parameter of RARE, respectively (Section 2.3). All ablation models combine the same five constituent models of GSE + RARE and were fitted on the validation set with the same sequential optimization as RARE. Simple average assigns equal weights to the five constituent models. Because the parameters were fitted sequentially, $\alpha$ only and $\alpha + \beta$ use the $\alpha$ and $\beta$ values of RARE (Table 3), whereas for $\alpha + \lambda$, which omits the second step, $\lambda$ was re-estimated on the validation set. In the last row, $\alpha + \beta + \lambda$, permuted $\sigma$, the fitted RARE parameters were applied after randomly permuting the standard deviation across constituent model predictions ($\sigma$) among test pixels, which removes the pixel-level disagreement information while preserving its distribution; values are the mean of 20 permutations. bMAE and MAE refer to the balanced mean absolute error and mean absolute error (m), respectively. Bold text denotes the best performance.

| **Metrics** | $R^2$ | **bMAE** | **MAE** | | | |
| --- | --- | --- | --- | --- | --- | --- |
| **Shots** | **All** | **All** | **All** | **Many** | **Med.** | **Few** |
| GSE Baseline | **0.72** | 5.46 | 3.43 | **2.58** | 4.61 | 12.31 |
| GSE + LDS-1 | 0.68 | 5.23 | 3.67 | 2.95 | 4.71 | **9.93** |
| GSE + RARE ($\alpha + \beta + \lambda$) | 0.70 | **5.22** | 3.49 | 2.68 | 4.66 | 10.67 |
| **Ablation of RARE components** | | | | | | |
| Simple average | 0.71 | 5.28 | 3.44 | 2.66 | **4.56** | 11.33 |
| $\alpha$ only | 0.72 | 5.42 | **3.41** | **2.58** | 4.59 | 12.17 |
| $\alpha + \beta$ | 0.71 | 5.24 | 3.46 | 2.66 | 4.62 | 10.90 |
| $\alpha + \lambda$ | 0.70 | 5.25 | 3.48 | 2.66 | 4.65 | 10.89 |
| $\alpha + \beta + \lambda$, permuted $\sigma$ | 0.72 | 5.39 | 3.43 | 2.61 | 4.59 | 11.96 |

## Figures

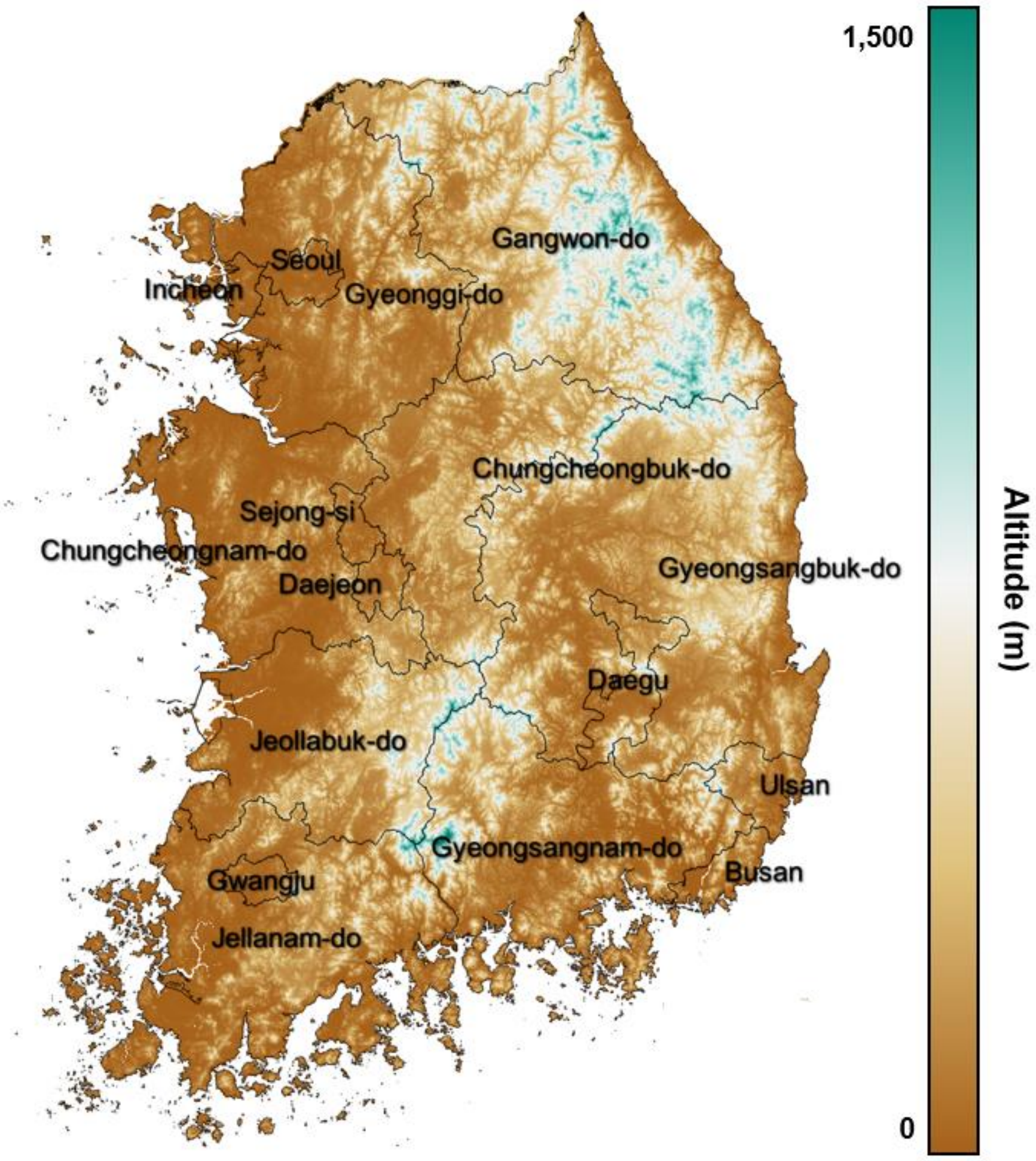

**Figure A. 1** Overview of the provinces and altitude in the study area. The altitude was derived from the Copernicus GLO-30 Digital Elevation Model.

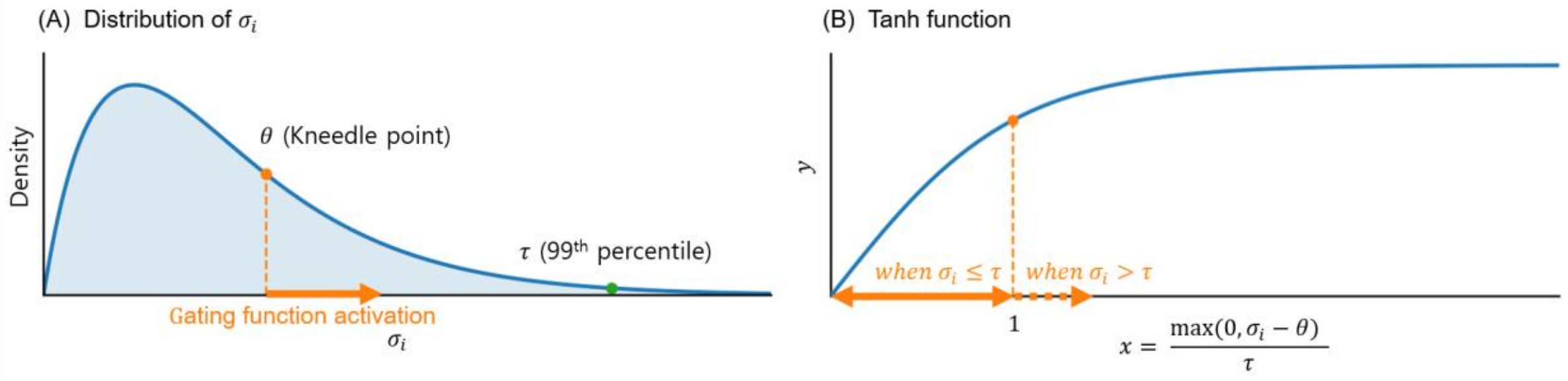

**Figure A. 2** Conceptual illustration of the gating parameters ($\boldsymbol{\theta}, \boldsymbol{\tau}$) used in Residual-corrected Adaptive Regression Ensemble (RARE) (Section 2.3). (A) The activation threshold $\boldsymbol{\theta}$ was determined as the knee point of the log density of $\boldsymbol{\sigma_i}$, while $\tau$ was set to the 99th percentile of $\boldsymbol{\sigma_i}$. The gating function is activated when $\boldsymbol{\sigma_i} \geq \boldsymbol{\theta}$. (B) Hyperbolic tangent transformation of the normalized model disagreement. Except for extreme $\boldsymbol{\sigma_i}$ values, $\tau$ scales

the input to the hyperbolic tangent function to approximately the range from zero to one, keeping the transformation primarily within its approximately linear region.

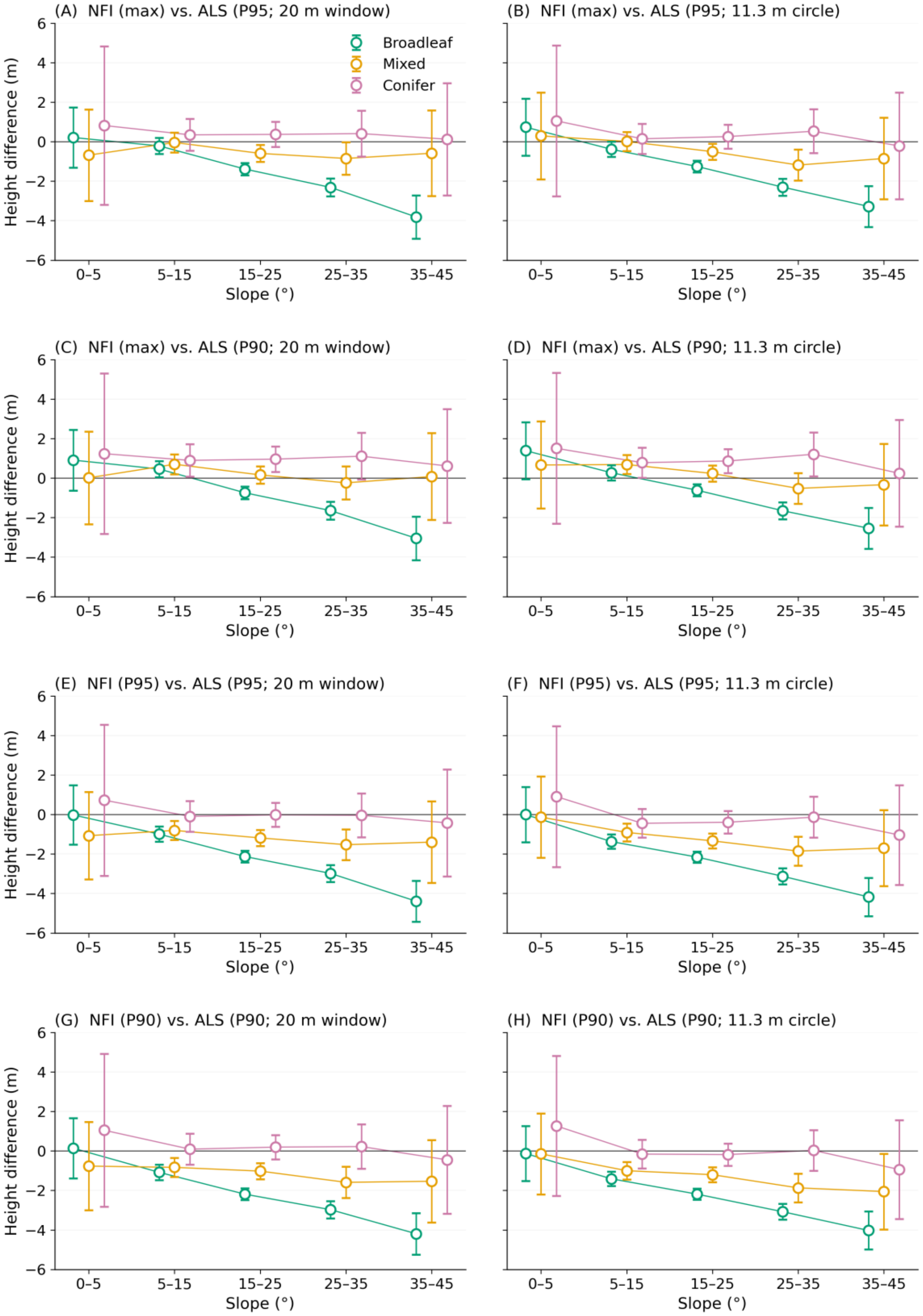

**Figure A. 3** Sensitivity of the NFI – ALS height difference to the height statistic and plot footprint. Height

difference is the estimated marginal mean (EMM) across slope bins for broadleaf, mixed, and coniferous forests, obtained from the NFI – ALS model described in Section 2.6 (Figure 10B). In (A-D), the NFI subplot-level maximum height is compared with the ALS $95^{th}$ (P95) and $90^{th}$ (P90) height percentiles. In (E-H), the same height statistic is used for both NFI and ALS. The left column uses the 20 m ALS window, and the right column uses an 11.3 m circular footprint to match the ALS footprint strictly to the NFI subplots.

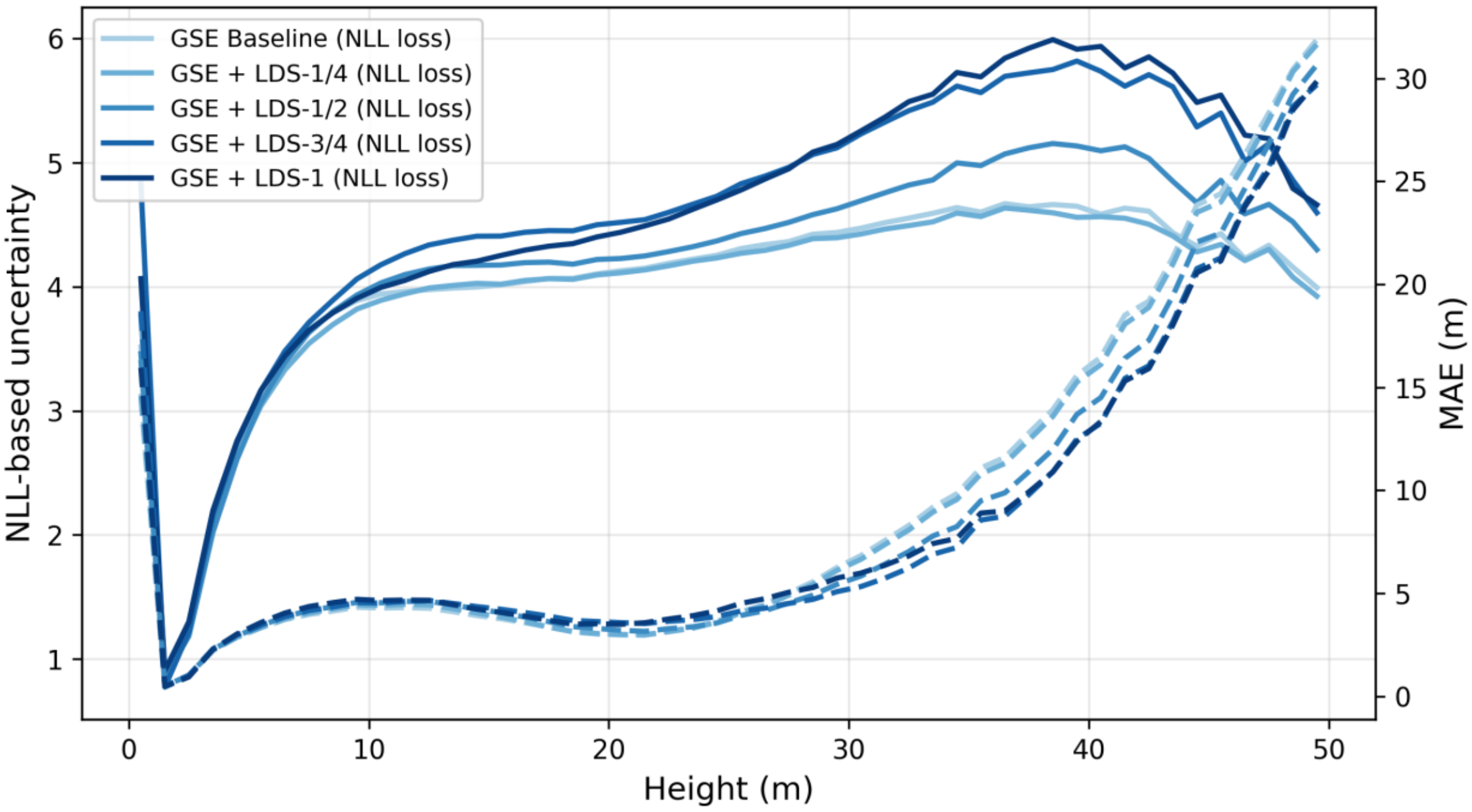

**Figure A. 4** Results of external experiments using a Laplace negative log-likelihood (NLL) loss for canopy height mapping. Solid lines indicate the predicted NLL-based uncertainty and dashed lines indicate test mean absolute error (MAE) across height bins for models trained with different Label Distribution Smoothing (LDS) magnitudes.